\documentclass[11pt]{article}

\usepackage[final]{acl}

\usepackage{times}
\usepackage{latexsym}

\usepackage[T1]{fontenc}

\usepackage[utf8]{inputenc}

\usepackage{microtype}

\usepackage{inconsolata}

\usepackage{graphicx}

\usepackage{annotation}

\usepackage{arydshln}

\usepackage{algorithm}
\usepackage{algpseudocode}

\usepackage[most]{tcolorbox}
\usetikzlibrary{tikzmark}
\usepackage{graphicx}
\usepackage{enumitem}
\usepackage{makecell}

\usepackage{booktabs}
\usepackage{multirow}

\usepackage{amsmath}

\usepackage{cleveref}
\usepackage{booktabs}
\usepackage{subcaption}
\usepackage{array}

\usepackage{soul}

\usepackage{caption}
\usepackage{subcaption}
\usepackage{booktabs}
\usepackage{multirow}
\usepackage{makecell}

\usepackage{enumitem}
\usepackage{amsmath}
\usepackage{svg}

\usepackage{amsfonts}
\usepackage{soul}

\usepackage{tabularx}             
\usepackage{colortbl}             
\definecolor{ourrow}{HTML}{EEF2FF}  
\usepackage[dvipsnames,table]{xcolor}
\definecolor{pastelBlue}{RGB}{174,198,207}   
\definecolor{pastelRed}{RGB}{255,179,186}      
\definecolor{pastelOrange}{RGB}{255,223,186}   
\definecolor{pastelGreen}{RGB}{203,240,191}    
\definecolor{pastelViolet}{RGB}{213,181,226}   
\definecolor{pastelYellow}{RGB}{255,255,204}   
\definecolor{pastelPurple}{RGB}{230,230,250}   
\definecolor{pastelPink}{RGB}{255,192,203}     
\definecolor{gateblue}{HTML}{4A90E2}
\definecolor{ragred}{HTML}{E57373}
\definecolor{stablelifestyle}{HTML}{FF8C00} 
\definecolor{periodichol}{HTML}{E4285C}     
\definecolor{transienttrend}{HTML}{FFC300}  

\usepackage{tcolorbox}
\tcbuselibrary{skins, breakable, listings}

\definecolor{promptTeal}{HTML}{006666}      
\definecolor{promptGray}{HTML}{F5F5F5}      
\definecolor{promptTextDark}{HTML}{333333}  

\newtcolorbox[auto counter, number within=section]{promptbox}[2][]{%
  enhanced,
  breakable,
  colback=promptGray,
  colframe=promptTeal,
  colbacktitle=promptTeal,
  coltitle=white,
  fonttitle=\bfseries\sffamily\small,
  title={\thetcbcounter: #2},
  sharp corners,
  boxrule=0.8pt,
  toptitle=1.5mm,
  bottomtitle=1.5mm,
  left=3mm,
  right=3mm,
  top=1.5mm,
  bottom=1.5mm,
  #1
}

\newtcblisting{promptcode}{%
  enhanced,
  breakable,
  colback=white,
  colframe=promptGray,
  boxrule=0.5pt,
  left=2mm,
  right=2mm,
  top=1mm,
  bottom=1mm,
  sharp corners,
  listing only,
  listing options={%
    basicstyle=\ttfamily\scriptsize,
    breaklines=true,
    breakatwhitespace=false,
    columns=flexible,
    keepspaces=true,
    showstringspaces=false,
    tabsize=2,
    xleftmargin=0pt,
  }
}

\newenvironment{prompttext}{%
  \par\vspace{2pt}%
  \small%
  \ttfamily%
  \setlength{\parindent}{0pt}%
  \setlength{\parskip}{3pt}%
}{%
  \par\vspace{2pt}%
}

\newtcolorbox{subpromptbox}[2][]{%
  enhanced,
  breakable,
  colback=promptGray!50,
  colframe=promptTeal!70,
  colbacktitle=promptTeal!70,
  coltitle=white,
  fonttitle=\bfseries\sffamily\small,
  title={#2},
  sharp corners,
  boxrule=0.6pt,
  toptitle=1.5mm,
  bottomtitle=1.5mm,
  left=3mm,
  right=3mm,
  top=1.5mm,
  bottom=1.5mm,
  grow to left by=3mm,
  grow to right by=3mm,
  #1
}

\newcommand{\approach}{GATE}

\newcommand{\approachfull}{Gated Access via Temporal Evidence}

\definecolor{gateblue}{HTML}{0064E0}
\definecolor{gateteal}{HTML}{00756C}
\definecolor{gatecoral}{HTML}{B83A3A}
\definecolor{gateink}{HTML}{1C2B33}
\definecolor{gatemuted}{HTML}{5F6B76}
\definecolor{gateline}{HTML}{8996A3}
\definecolor{gatesoftblue}{HTML}{E7F0FC}
\definecolor{gatesoftteal}{HTML}{E4F3F0}
\definecolor{gatesoftcoral}{HTML}{F8E8E6}
\definecolor{gatesoftgray}{HTML}{F1F3F5}
\definecolor{gatesoftgreen}{HTML}{D4F4E9}
\colorlet{tblhead}{gatesoftgray}
\colorlet{tblbest}{gatesoftblue}
\colorlet{tblbandfill}{gatesoftgray!55!white}

\newcommand{\finding}[2]{%
  \begin{tcolorbox}[enhanced,frame hidden,boxrule=0pt,arc=2.5mm,
    colback=gatesoftblue,left=9pt,right=7pt,top=6pt,bottom=6pt,
    borderline west={2.5pt}{0pt}{gateblue},
    before skip=\medskipamount,after skip=\medskipamount]
    {\color{gateblue}\sffamily\bfseries Finding #1.} #2%
  \end{tcolorbox}%
}

\newcommand{\tblbandtextstyle}{%
  \rmfamily\scriptsize\mdseries\itshape\color{gatemuted}%
}
\newlength{\tblbandindent}
\newlength{\tblbandraise}
\newlength{\tblbandbefore}
\newlength{\tblbandtop}
\newlength{\tblbandbottom}
\newcommand{\na}{{\color{gatemuted}---}}
\newcommand{\heroname}[1]{\textbf{\color{gateblue}#1}}

\newcommand{\bestpill}[1]{\tikz[baseline=(X.base)]{\node[fill=gatesoftgreen,rounded corners=2pt,inner xsep=2pt,inner ysep=1.2pt,anchor=base](X){\textbf{#1}};}}

\newcommand{\dn}{{\color{gatemuted}$\downarrow$}}
\newcommand{\up}{{\color{gatemuted}$\uparrow$}}
\newlength{\sigw}
\newcommand{\sig}[1]{\textcolor{gatemuted}{\makebox[\sigw][l]{\scriptsize$^{#1}$}}}
\newcommand{\signo}{\makebox[\sigw][l]{}}

\newcommand{\rmk}[1]{\tikzmark{#1}}
\newcommand{\rowfill}[4]{%
  \coordinate (rfL) at (pic cs:#2);
  \coordinate (rfY) at (pic cs:#4);
  \fill[#1,rounded corners=2.5pt]
    ([yshift=-2.9pt]rfL |- rfY) rectangle
    ([xshift=#3,yshift=8.9pt]rfL |- rfY);
}
\newcommand{\bandrowfill}[4]{%
  \coordinate (brfL) at (pic cs:#2);
  \coordinate (brfY) at (pic cs:#4);
  \fill[#1,rounded corners=2.5pt]
    ([yshift=-\tblbandbottom]brfL |- brfY) rectangle
    ([xshift=#3,yshift=\tblbandtop]brfL |- brfY);
}
\newcommand{\spanfill}[4]{%
  \coordinate (sfL) at (pic cs:#2);
  \coordinate (sfR) at (pic cs:#3);
  \coordinate (sfY) at (pic cs:#4);
  \fill[#1,rounded corners=2.5pt]
    ([yshift=-2.9pt]sfL |- sfY) rectangle
    ([yshift=8.9pt]sfR |- sfY);
}
\newcommand{\tblband}[3]{%
  \multicolumn{#1}{@{}l@{}}{%
    \rmk{#2}\hspace{\tblbandindent}%
    \raisebox{\tblbandraise}{\strut{\tblbandtextstyle #3}}%
  }%
}

\newif\ifshowrevisions
\showrevisionstrue
\newif\ifshowauthorchecks
\showauthorcheckstrue
\definecolor{revisionred}{RGB}{0,0,0} 
\DeclareRobustCommand{\rev}[1]{{\ifshowrevisions\color{revisionred}\fi #1}}

\title{Which Memories Should a Dialogue Agent Use? \\ Utility-Based Access to Long-Term Memory}

\author{
  \textbf{Anne Dedert}\textsuperscript{1}%
  \thanks{Equal contribution; author order is alphabetical.},
  \textbf{Frederic Kirstein}\textsuperscript{2}\footnotemark[1]%
  \thanks{Corresponding author.},
  \textbf{Terry Ruas}\textsuperscript{2},
  \textbf{Bela Gipp}\textsuperscript{2}
  \\
  \textsuperscript{1}Heinrich Heine University Düsseldorf, Germany \quad
  \textsuperscript{2}University of Göttingen, Germany
  \\
  \texttt{frederic.kirstein@uni-goettingen.de}
}

\begin{document}
\maketitle
\AddAnnotationRef{}
\begin{abstract}

Stateful dialogue agents can store the information needed for a request yet answer from stale or distracting memories.
Memory access must therefore determine which stored information reaches the generator.
Existing systems largely rely on embedding similarity, which captures topical relatedness but not whether a memory remains valid, matters to the user, or may harm the answer.
We formulate access as a utility decision and introduce \approach{}, a training-free inference-time policy that scores candidate memories along three dimensions.
\texttt{Persistence} estimates temporal validity, \texttt{Benefit} captures long-term user value, \rev{\texttt{Cost} penalizes situational mismatch as a proxy for potential inclusion harm.}
\approach{} ranks candidates by this utility and operates on candidate pools from existing memory stores.
Across LoCoMo and LongMemEval, \approach{} improves a human-validated large language model judge score by 10.95 and 2.6 points over a same-store similarity baseline, particularly on questions that require temporal resolution or combining several memories.
Applied to A-Mem's candidate pool, it improves the judge score by 16.4 points without retraining.
Ablations show that the three terms address distinct failure modes and that \texttt{Cost} is necessary across the evaluated question types.
These results establish memory access as a separate dimension of long-term memory quality, while its reliability remains dependent on the language model-based utility estimates.\footnote{The code is available as described in \Cref{app:repository}}

\end{abstract}

\section{Introduction} \label{sec:introduction}

\begin{figure}[t]
  \centering
  \includegraphics[width=0.98\linewidth]{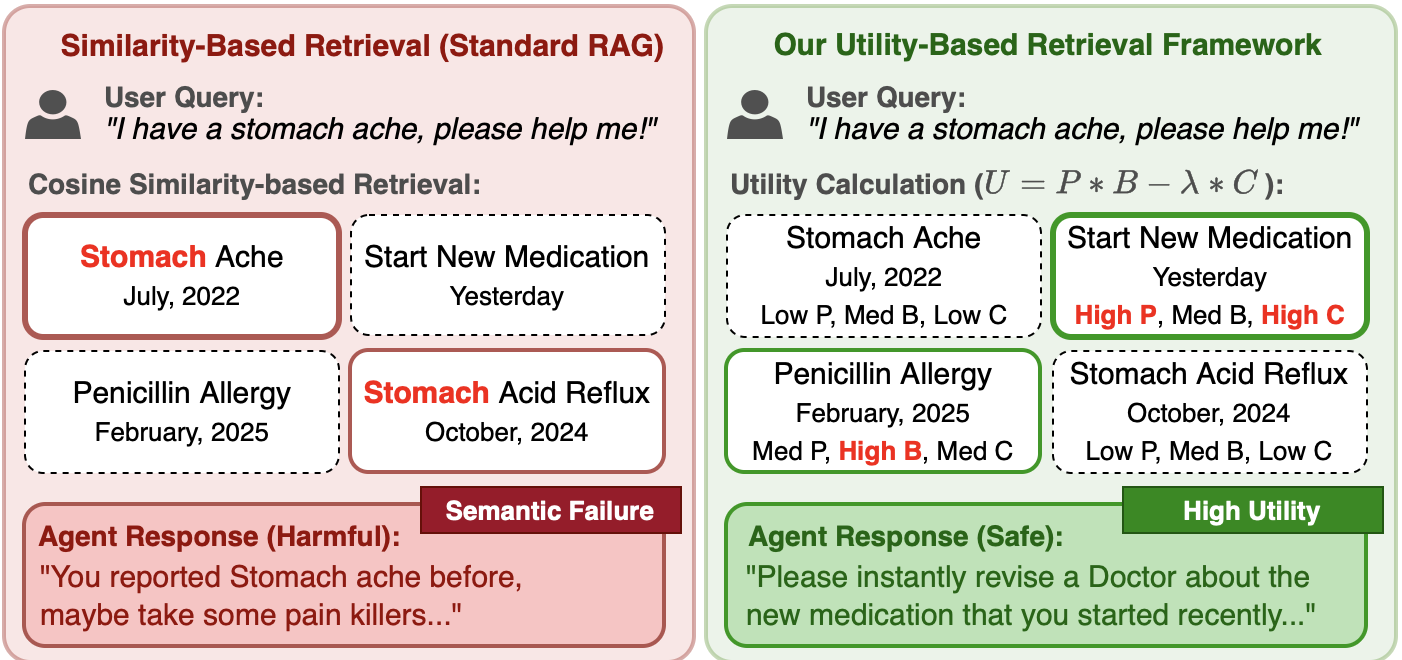}
  \captionsetup{font=small}
  \caption{Similarity can retrieve the wrong memory. The decisive fact can sit far from the query in embedding space because validity and user stakes are not geometric properties.}
  \label{fig:current_state}
\end{figure}

\begin{figure*}[t!]
\centering
\includegraphics[width=.86\textwidth]{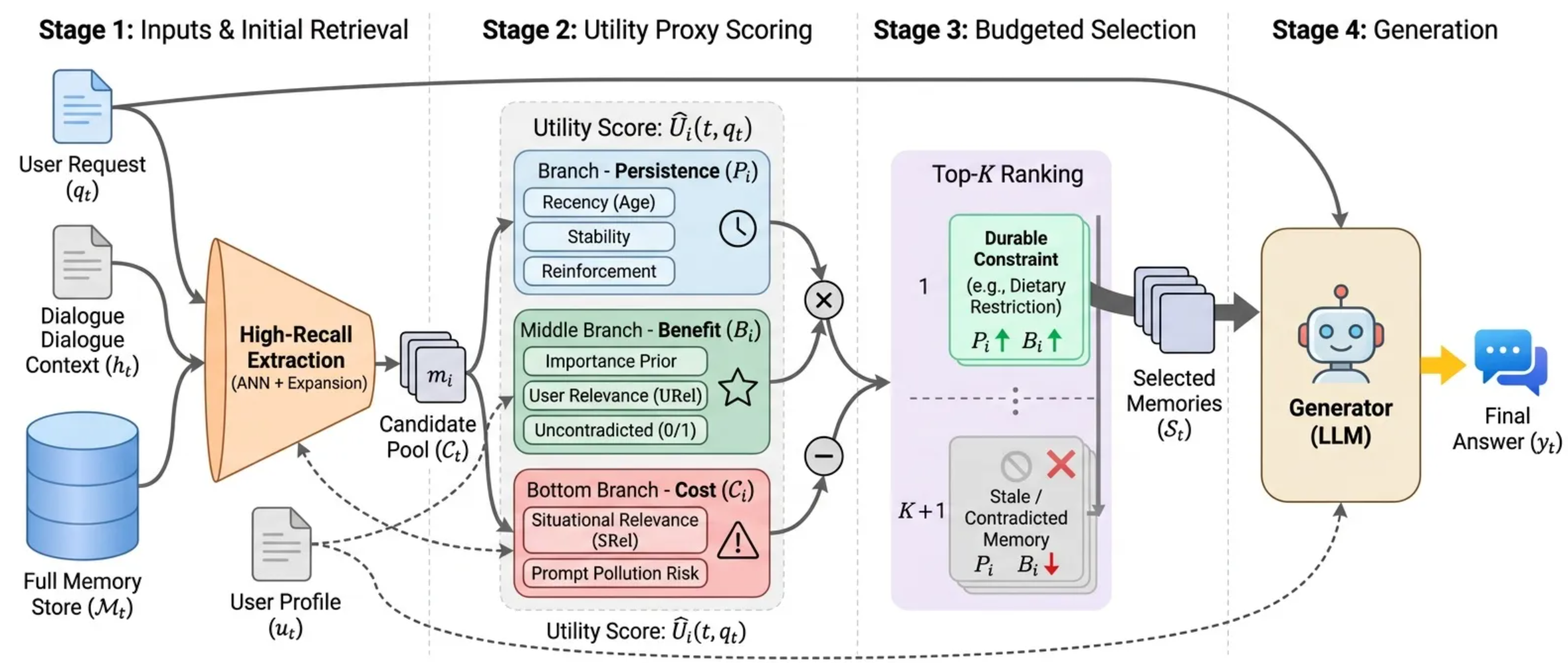}
\caption{Overview of the memory selection pipeline of \approach{}.  
}
\label{fig:main_figure}
\end{figure*}


A dialogue agent can store the right fact and still answer from the wrong evidence.
Long-term memory systems accumulate user facts, preferences, and events across sessions, although only a small subset can usefully enter the prompt \citep{tian2025leveraging,cui2025loom}. 
Most work improves how this memory is built and maintained, through forgetting mechanisms \citep{ZhongGGY24}, graph updates \citep{ChhikaraKAS25a}, or self-organizing networks \citep{xu_-mem_2025}, while access commonly remains embedding-based \citep{park_simulacra,ChhikaraKAS25a,xu_-mem_2025}.
Similarity finds topical matches without establishing whether a memory remains valid, matters to the
user, or will interfere with generation \citep{tan_prospect_2025,zhang_utility-focused_2025,Shi_distraction}. 
\rev{For example, when a user reports a stomach ache, older complaints may displace a recent medication or allergy} (\Cref{fig:current_state}), yielding a fluent answer from the wrong part of the user's history. This causes \emph{distraction} when selected memories add no useful evidence and \emph{evidence pollution} when they steer the generator toward a wrong answer \citep{Shi_distraction,liu-etal-2024-lost,Cuconasu_Noise}.


Recent work focuses directly on memory access. 
LD-Agent retrieves from separate short- and long-term event memories, RMM adapts a reranker using the generator's cited evidence, and utility-aware retrieval augmented generation (RAG) trains retrievers for downstream generative usefulness \citep{li_hello_2025,tan_prospect_2025,zhang_utility-focused_2025}.
Together, these methods establish downstream usefulness as a goal for memory access.
Persistent memory introduces additional structure because superseded facts can remain topically relevant, important user facts can be irrelevant to the current question, and valid memories can disrupt generation. 
These cases arise from different signals and require different treatment.
Current access objectives absorb them into topic or aggregate usefulness scores, leaving their roles implicit. 
The missing access objective must represent temporal validity, longer-term user value, and query-conditioned inclusion harm separately.


We formulate memory access as utility-based admission and introduce \approach{} (\approachfull{}), a training-free inference-time policy (\Cref{fig:main_figure}).
A memory is worth surfacing only if it is still current, relevant to the user's long-term situation, and applicable to the present request but not merely topically adjacent to it.
\approach{} scores each candidate with three structured terms.
\emph{Persistence} estimates whether it remains valid, \emph{Benefit} estimates its longer-term value to the user, and \rev{\emph{Cost} uses situational mismatch as a proxy for potential harm to the current answer.}
Persistence scales Benefit, while Cost reduces net utility.
\rev{\approach{} rejects candidates with non-positive utility and fills at most $K$ slots with the remaining highest-scoring memories.}


We evaluate \approach{} on \texttt{LoCoMo} \citep{maharana_evaluating_2024} and \texttt{LongMemEval} \citep{wu_longmemeval_2025}.
Holding the writer, store, and generator fixed, \approach{} improves the human-validated judge score over similarity-based access by $10.95$ points on \texttt{LoCoMo} and $2.6$ points on \texttt{LongMemEval}.
The largest gains occur on temporal and multi-memory questions, where current validity and retrieved-set composition matter most.
A same-pool control shows that utility ranking improves over LLM reranking alone.
Applied to A-Mem's candidate pool, the policy gains $16.4$ points without retraining. 
Ablations localize the three terms to different failure modes and show that Cost is necessary across the evaluated question types.
These results establish access as a separate dimension of memory quality, with reliability conditional on the metadata and LLM-based estimates supplied to the utility proxy.


This paper makes three contributions:
\begin{itemize}[noitemsep, topsep=0pt, leftmargin=*]
    \item We formulate a structured memory-selection objective that separates temporal validity, user value, and inclusion harm.
    \item We instantiate this objective in our training-free policy \approach{}.
    \item We provide a controlled empirical comparison that isolates the access policy and tests its transfer across memory architectures.
\end{itemize}


\section{Related Work} \label{sec:related_work}

\paragraph{Long-term memory construction.}

Long-term dialogue systems have mainly advanced the representation and maintenance of memory.
MemoryBank applies an Ebbinghaus-inspired forgetting mechanism \citep{ZhongGGY24}, Mem0 updates a graph through explicit memory operations \citep{ChhikaraKAS25a}, and A-Mem organizes memories into a
self-evolving knowledge network \citep{xu_-mem_2025}. 
Each system couples its writer, store, and retrieval policy, so end-to-end comparisons cannot assign their gains to one component.
\approach{} takes the completed store and changes selection, making access complementary to memory construction and independently measurable.

\paragraph{Memory access and retrieval refinement.}
A second line of work modifies the access policy itself.
RMM \citep{tan_prospect_2025} organizes memories into topic representations and trains a reranker through reinforcement learning.
LD-Agent \citep{li_hello_2025} combines semantic similarity with topic overlap and time decay.
Recent methods target more specific access signals. 
Temporal Semantic Memory represents event time and retrieves duration-consistent memories \citep{su2026temporal}, and PPRO uses a persistent user profile to guide ranking and trains a query rewriter from retrieval and answer feedback \citep{jiang2026ppro}.
These methods improve access through topic structure, learned feedback, temporal representation, or profile-guided optimization.
\approach{} brings temporal validity, user value, and inclusion harm into one training-free utility-based access policy whose components remain individually inspectable.


\paragraph{Utility-aware retrieval and personalized RAG.}
Research on RAG has established that topical relevance and downstream usefulness measure different properties.
Self-RAG learns retrieval and evidence critique \citep{asai2024selfrag}, METRAG combines similarity and utility signals \citep{DBLP:journals/corr/abs-2405-19893}, and utility-focused annotation trains retrievers from LLM judgments of generative usefulness \citep{zhang_utility-focused_2025}.
Uplift-RAG defines document utility as its marginal contribution beyond the model's internal knowledge
\citep{qu-etal-2025-uplift}. 
Studies of context distraction show why selection must also account for evidence that degrades generation \citep{Shi_distraction,liu-etal-2024-lost,Cuconasu_Noise}.
This literature primarily studies corpus retrieval for a current query.
\approach{} adopts this generation-centered notion of utility for persistent personal memory.
Its score represents changing validity, user-specific value, and inclusion harm.




\rev{\paragraph{Temporal and agentic memory systems.}
TReMu combines timeline summaries with code-based temporal reasoning \citep{ge-etal-2025-tremu}; APEX-MEM uses temporally grounded property graphs and a retrieval agent to resolve evolving information \citep{banerjee-etal-2026-apex}. TiMem organizes observations into a temporal hierarchy with complexity-aware recall \citep{li2026timem}, while Zep maintains temporal relationships in a knowledge graph \citep{rasmussen2025zep}. These systems already use temporal structure during access. GATE's distinction is its explicit $P_iB_i-C_i$ scoring rule over a supplied candidate pool, with separate temporal support, user-value, and situational-mismatch terms. Its experiments isolate this policy within fixed stores; they do not establish superiority to these complete systems.

\paragraph{Efficiency and adaptive retrieval.}
LightMem reduces memory-processing overhead through compression, topic-based consolidation, and offline updates \citep{fang2026lightmem}. GAM retains history in a page store and constructs query-specific context through a researcher agent \citep{yan2025general}. These approaches allocate computation differently across writing, consolidation, and query-time retrieval. GATE adds scoring calls at read time. A direct efficiency ranking would require matched backbones, evidence budgets, and accounting boundaries; our cost analysis measures GATE against the configurations actually evaluated.
}

\section{Methodology} \label{sec:methodology}


\subsection{Problem Setup}
\label{sec:method_setup}

At turn $t$, a stateful dialogue agent receives the user's current request $q_t$, the recent dialogue context $h_t$, a persistent memory store $\mathcal{M}_t = \{m_i\}$ that accumulates across sessions, and a persistent user profile $u_t$ that summarizes durable user attributes.
An upstream writer produces $\mathcal{M}_t$ and $u_t$ before turn $t$ (\Cref{sec:operationalization}).
\approach{} operates on this state before the answer generator is called.
We hold the writer fixed and study which subset of the resulting store should reach the generator.

Each memory $m_i=(x_i,e_i,\eta_i)$ stores an atomic fact $x_i$, an embedding $e_i$ for candidate retrieval, and metadata $\eta_i$ required by the access policy.
This metadata includes the fact type, ingestion and re-statement times, the writer's importance prior, contradiction links, and links to related memories. 
We assume that the writer merges redundant facts during ingestion, for example through statement-context aggregation \citep{kirstein-etal-2025-frame}. 
\rev{This reduces duplication but does not guarantee independence: useful memories may overlap or become informative only in combination. The item-wise approximation does not explicitly optimize such set interactions.} 
This metadata interface separates \approach{} from the internal organization of a particular store.

A memory selector $\pi(q_t, h_t, \mathcal{M}_t) \rightarrow S_t \subseteq \mathcal{M}_t$ returns a bounded subset of size $K$.
The ideal selector picks the subset that maximizes downstream answer quality,
\begin{equation}
S_t^\star \in \arg\max_{S \subseteq \mathcal{M}_t,\; |S| \le K}\; Q\!\left(y(q_t,h_t,S),\, y_t^\star\right),
\label{eq:ideal_selector}
\end{equation}
where $y(q_t, h_t, S)$ is the generator's answer conditioned on $S$ and $y_t^\star$ is the gold answer.
A memory is therefore valuable only to the extent that including it improves the present answer.
The oracle cannot be evaluated at retrieval time, since $y_t^\star$ is unknown and the number of admissible subsets is combinatorial in $|\mathcal{M}_t|$.
We therefore approximate it with a retrieval-time proxy that scores each candidate based on the quantities available before generation.

A memory selector $\pi(q_t,h_t,u_t,\mathcal{M}_t)\rightarrow S_t\subseteq\mathcal{M}_t$ admits a bounded subset with $|S_t|\leq K$.
The ideal selector chooses the subset that maximizes downstream answer quality,
\begin{equation}
S_t^\star\in\arg\max_{S\subseteq\mathcal{M}_t,\;|S|\leq K}
Q\!\left(y(q_t,h_t,u_t,S),y_t^\star\right),
\label{eq:ideal_selector}
\end{equation}
where $y(q_t,h_t,u_t,S)$ is the generator's answer conditioned on the admitted
memories, $y_t^\star$ is the gold answer, and $Q$ measures answer quality.
The objective defines memory usefulness through its contribution to the current response.
Computing this subset is infeasible at retrieval time because the correct
answer is unknown and the number of admissible subsets is combinatorial in $|\mathcal{M}_t|$.
\approach{} therefore estimates each candidate's contribution using signals available before generation.

\subsection{Utility Proxy}
\label{sec:utility_formalization}

Embedding similarity efficiently finds memories related to the query.
However, relatedness alone does not justify placing a memory in the generator's context prompt. 
It does not show whether the memory still applies, matters to the user, or helps with the current request. 
\approach{} therefore treats these as separate parts of the admission decision.

\approach{} evaluates each memory candidate along three dimensions. \emph{Persistence} estimates whether the memory retains temporal support. 
\emph{Benefit} estimates whether it carries applicable value for the user. 
\rev{\emph{Cost} penalizes query-conditioned mismatch as a proxy for potential inclusion harm.} For a candidate $m_i$, the item-wise score is
\begin{equation}
\widehat{U}_i(t,q_t)=P_i(t)\,B_i(t)-C_i(t,q_t),
\label{eq:utility_itemwise}
\end{equation}
where $P_i(t)$ is Persistence, $B_i(t)$ is Benefit, and $C_i(t,q_t)$ is Cost.
The cost weight $\lambda_C$ is absorbed into $C_i$ in \Cref{eq:risk}.


\subsection{Estimating Persistence, Benefit, and Cost}
\label{sec:utility_terms}

\paragraph{Persistence.}
Persistence estimates whether a stored fact still applies.
The memory text records what was true when the fact was written.
It does not reveal whether the user's state has since changed \citep{chao2026stale}. 
A stale memory can therefore remain highly similar to the query and outrank a newer fact \citep{wu_longmemeval_2025}. 
We estimate Persistence from recency, stability, and reinforcement.

\emph{Recency} $\phi_i^{\mathrm{rec}}(t)=\log(1+a_i(t))$ grows with memory age
$a_i(t)$.
Older facts have had more opportunity to become stale, an intuition also used by the Ebbinghaus-inspired forgetting mechanism in MemoryBank \citep{ZhongGGY24}. 
The logarithm limits the effect of age because durable  facts can remain valid for long periods without being mentioned.
\emph{Stability} $\phi_i^{\mathrm{stab}}=-\mathrm{CV}_i^2/(\mathrm{CV}_i^2+1)$ uses the coefficient of variation $\mathrm{CV}_i$ of the intervals between re-statements.
Irregular intervals indicate a more volatile fact. 
The bounded transformation keeps the feature comparable across memories.
\emph{Reinforcement}
\begin{equation*}
\phi_i^{\mathrm{reinf}}(t)=
\sum_{t_{i,j}\in R_i}\exp\!\left[-\gamma(t-t_{i,j})\right]
\end{equation*}
adds support whenever the user repeats the fact.
Here, $R_i$ contains its re-statement times, and the support from each mention decays at rate $\gamma>0$.

We compose these features additively,
\begin{equation}
P_i(t)=w_0+w_1\phi_i^{\mathrm{rec}}(t)
+w_2\phi_i^{\mathrm{stab}}+w_3\phi_i^{\mathrm{reinf}}(t).
\label{eq:persistence}
\end{equation}
The additive form keeps each temporal signal visible and independently tunable.\footnote{A multiplicative or non-linear composition couples the features and obscures which signal drives the score on which slice, complicating weight calibration and the per-feature ablations in \Cref{sec:ablations}.}
At write time, a classifier labels the fact as an \emph{identity} (enduring attributes), \emph{preference} (subjective opinions), or \emph{event} (time-bound occurrences).
\approach{} uses a separate weight vector $\mathbf{w}_c$ for each type because enduring attributes, subjective preferences, and time-bound events change at different rates. 


\paragraph{Benefit.}
Benefit estimates whether a memory that still applies is worth a prompt slot.
A current memory may carry little value for the user and displace more useful evidence.
We estimate Benefit from general importance, relevance to the user profile, and explicit supersession status.

The importance prior $I_i\in[0,1]$ is assigned at write time and estimates the
fact's long-term importance, following the use of per-memory importance scores
in Mem0 \citep{ChhikaraKAS25a}.
For example, a medical restriction can receive a high prior independent of the current query.
A casual aside receives a lower prior.
The user-relevance score $\textsc{URel}(x_i,u_t)\in[0,1]$ measures how the fact relates to the persistent user profile \citep{DBLP:journals/corr/abs-2407-09394,li_hello_2025}.
It can preserve a preference, goal, or constraint whose importance is not evident from query similarity.
The binary gate $g_i(t)$ is zero when the writer has linked $m_i$ to a newer contradiction.


The writer builds $u_t$ for each speaker from identity attributes, interests,
preferences, goals, and dislikes. 
It keeps the latest supported identity values and merges near-duplicate list entries using embedding similarity.
The same profile conditions $\textsc{URel}$ and is later passed to the answer generator.


We compose these signals multiplicatively,
\begin{equation}
B_i(t)=I_i\cdot\textsc{URel}(x_i,u_t)\cdot g_i(t).
\label{eq:benefit}
\end{equation}
The product requires that the memory is important, matters to this user, and remains free of an explicit supersession link.
The contradiction gate responds to a specific update identified by the writer. 
Persistence separately estimates whether a fact still applies from its age and re-statement history.
$\textsc{URel}$ is produced by an LLM scorer whose prompt appears in
\Cref{app:scorer_prompts}.

\paragraph{Cost.}
A memory may still be a poor choice for the current request after passing the Persistence and Benefit checks. 
It can pull the generator off topic \citep{Shi_distraction}, occupy space needed by stronger evidence \citep{liu-etal-2024-lost}, or introduce a misleading frame \citep{Cuconasu_Noise}. 
Cost estimates this potential harm before generation.

We use situational relevance $\textsc{SRel}(q_t,x_i)\in[0,1]$ as a proxy. 
An LLM scorer estimates how directly the memory supports the request.
\rev{Cosine similarity does not directly assess whether a memory answers, clarifies, or provides necessary context for the query} \citep{DBLP:journals/corr/abs-2405-19893}; the LLM scorer makes this assessment before generation. 
\rev{This penalty is a transformed relevance score, not a measured change in answer quality caused by including the memory. Its ablation tests the usefulness of the penalty within the pipeline, not the accuracy of a causal harm estimate.}
The resulting penalty is
\begin{equation}
C_i(t,q_t)=\lambda_C\bigl(1-\textsc{SRel}(q_t,x_i)\bigr)^2.
\label{eq:risk}
\end{equation}
The penalty remains small when situational relevance is high and grows quadratically as the mismatch increases.
Memories supported by Persistence and Benefit therefore need to be closer to the current request when their mismatch is severe.

Together, the three terms determine admission.
Multiplying Persistence and Benefit ties a memory's user value to evidence that the fact still applies. 
The contradiction gate removes memories known to be superseded. 
Cost lowers the score when a memory poorly fits the current request. 
\approach{} admits candidates with $\widehat{U}_i(t,q_t)>0$ and returns the highest-scoring memories up to $K$. 


\subsection{Operationalization}
\label{sec:operationalization}

Scoring the full store with LLMs is expensive, so \approach{} first constructs a smaller candidate pool. 
ANN retrieves 50 memories, linked-memory expansion adds related facts, and cosine similarity narrows the pool to 25 \citep{douze2024faiss}. 
A batched LLM reranker assigns $\textsc{SRel}$ and retains 20 candidates. 
\approach{} then computes Persistence, Benefit, and Cost, rejects non-positive utilities, and admits up to $K$ memories. 
It reuses the reranker's $\textsc{SRel}$ values for Cost. 
More detail is in \Cref{app:hyperparameters}.



\section{Experiments} \label{sec:experiments}

We organize the evaluation around three experiments:
The first experiment (E1) tests whether the access policy improves answer quality when the writer and store are fixed (\Cref{subsec:e1_access}). 
The second experiment (E2) tests whether its gains concentrate on the temporal and multi-memory questions it was designed to address (\Cref{subsec:e2_where}). 
The third experiment (E3) tests whether the gain transfers across memory and answer architectures (\Cref{subsec:e3_transfer}).

\subsection{Experimental Setup}
\label{sec:setup_rewrite}

\paragraph{Benchmarks.}
We evaluate on \texttt{LoCoMo} \citep{maharana_evaluating_2024} and \texttt{LongMemEval} \citep{wu_longmemeval_2025}, which test memory use across sessions and include questions about multiple memories, temporal relations, and knowledge updates (\Cref{app:dataset_statistics}). 
Our analysis focuses on \texttt{LoCoMo}'s multi-hop and temporal questions and \texttt{LongMemEval}'s multi-session and temporal questions. 
These slices directly test the two problems targeted by \approach{}. 
Multi-memory questions require a complete evidence set without distracting memories.
Temporal questions require current facts to outrank stale, topically related alternatives.

\paragraph{Backbone and calibration.}
\rev{We use \texttt{gpt-5-mini} as primary model for generation (alternatives in \Cref{sec:ablations}).}
Retrieval systems use \texttt{all-MiniLM-L6-v2} as the 384-dimensional embedding model and select at most $K=5$. 
We calibrate the type-specific Persistence weights and select $\lambda_C=1.5$ on a held-out \texttt{LoCoMo} development split.
Both are transferred unchanged to all other experiments (\Cref{app:lambda,app:hyperparameters}). 
Remaining settings appear in \Cref{app:implementation}.

\paragraph{Baselines.}
The main attribution control is same-store \textsc{RAG}, which replaces \approach{} with cosine top-$K$ access and keeps the writer, store, generator, and selection cap fixed. 
Full Context measures the effect of supplying unfiltered history. 
MemoryBank \citep{ZhongGGY24}, Mem0 \citep{ChhikaraKAS25a}, and A-Mem \citep{xu_-mem_2025} provide end-to-end comparisons with complete memory architectures.
LD-Agent \citep{li_hello_2025} and RMM \citep{tan_prospect_2025} represent prior work that modifies memory access.
These prior systems retain their own stores, so they contextualize overall
performance without isolating the access policy.
Complete configurations appear in \Cref{app:baseline_configs}.

\paragraph{Metrics.}
Our primary metric is a human-validated LLM-judge correctness score \citep{zheng2023judging} that assigns a binary label using the topic-tolerant \texttt{LoCoMo} rubric \citep{ChhikaraKAS25a} and the strict \texttt{LongMemEval} rubric \citep{wu_longmemeval_2025}.
We average labels within each slice and scale the result to $[0,100]$. 
As backbone for the judge we use Claude Opus 4.7 to reduce self-preference \citep{panickssery2024llm}.
Human validation on 238 \texttt{LoCoMo} and 228 \texttt{LongMemEval} responses yields \rev{$\kappa\geq0.94$} between annotators and \rev{$\kappa\geq0.84$} with the judge (\Cref{app:human_eval}).
Judge-score comparisons use paired bootstrap tests over questions\footnote{With $N=10{,}000$ resamples, markers denote ${}^{*}p<.05$, ${}^{**}p<.01$, ${}^{***}p<.001$, and ${}^{\dagger}p<.10$ against the reference named in each caption (\Cref{app:significance}).
}.
We report F1 and BLEU as secondary lexical-overlap metrics \citep{papineni_bleu_2001,liu2016not,reiter2018structured}.
Precision@5, Recall@5, and nDCG@5 measure selection before generation 
\citep{thakur2021beir} (further details in \Cref{app:retrieval_quality}).

\begin{table*}[t]
\centering
\scriptsize
\setlength{\tabcolsep}{1.5pt}
\renewcommand{\arraystretch}{1.25}
\setlength{\aboverulesep}{0.2ex}
\setlength{\belowrulesep}{0.35ex}

\begin{tikzpicture}[overlay,remember picture]
  \spanfill{tblhead}{locomoSingleL}{locomoSingleR}{locomoSingleL}
  \spanfill{tblhead}{locomoMultiL}{locomoMultiR}{locomoMultiL}
  \spanfill{tblhead}{locomoTemporalL}{locomoTemporalR}{locomoTemporalL}
  \spanfill{tblhead}{locomoOpenL}{locomoOpenR}{locomoOpenL}
  \spanfill{tblhead}{locomoAvgL}{locomoAvgR}{locomoAvgL}
  \bandrowfill{tblbandfill}{locomoTL}{\textwidth}{locomoControls}
  \bandrowfill{tblbandfill}{locomoTL}{\textwidth}{locomoBundled}
  \rowfill{gatesoftblue}{locomoTL}{\textwidth}{locomoGate}
\end{tikzpicture}%
\begin{tabular*}{\textwidth}{
  @{}l@{\hspace{4pt}}
  r@{\hspace{3pt}}r@{\hspace{3pt}}r
  @{\extracolsep{\fill}}r@{\extracolsep{0pt}\hspace{3pt}}r@{\hspace{3pt}}r
  @{\extracolsep{\fill}}r@{\extracolsep{0pt}\hspace{3pt}}r@{\hspace{3pt}}r
  @{\extracolsep{\fill}}r@{\extracolsep{0pt}\hspace{3pt}}r@{\hspace{3pt}}r
  @{\extracolsep{\fill}}r@{}
}
\toprule
\multirow{2}{*}{\rmk{locomoTL}\textbf{Method}}
 & \multicolumn{3}{c}{\rmk{locomoSingleL}\hfill\textbf{Single-hop}\hfill\rmk{locomoSingleR}}
 & \multicolumn{3}{c}{\rmk{locomoMultiL}\hfill\textbf{Multi-hop}\hfill\rmk{locomoMultiR}}
 & \multicolumn{3}{c}{\rmk{locomoTemporalL}\hfill\textbf{Temporal}\hfill\rmk{locomoTemporalR}}
 & \multicolumn{3}{c}{\rmk{locomoOpenL}\hfill\textbf{Open domain}\hfill\rmk{locomoOpenR}}
 & \multicolumn{1}{c}{\rmk{locomoAvgL}\hfill\textbf{Avg.}\hfill\rmk{locomoAvgR}} \\
\cmidrule(lr){2-4}
\cmidrule(lr){5-7}
\cmidrule(lr){8-10}
\cmidrule(lr){11-13}
\cmidrule(lr){14-14}
 & F1 & BLEU & \textbf{J} \up\signo
 & F1 & BLEU & \textbf{J} \up\signo
 & F1 & BLEU & \textbf{J} \up\signo
 & F1 & BLEU & \textbf{J} \up\signo
 & \textbf{J} \up\signo \\
\midrule
\tblband{14}{locomoControls}{Controls} \\
RAG (same store)
  & 18.62 & 3.64 & 53.19\signo
  & 19.14 & 4.00 & 56.25\signo
  & 38.70 & 10.07 & 58.25\signo
  & 27.71 & 8.93 & 63.13\signo
  & 57.70\signo \\
Full-Context
  & 36.62 & 8.98 & \bestpill{76.25}\signo
  & 36.62 & 8.28 & 57.40\signo
  & 20.69 & 4.61 & 47.42\signo
  & 47.71 & 17.61 & \bestpill{87.31}\signo
  & 67.09\signo \\
\addlinespace[\tblbandbefore]
\tblband{14}{locomoBundled}{Bundled-writer systems} \\
MemoryBank
  & 5.00 & 4.77 & \na\signo
  & 5.56 & 5.94 & \na\signo
  & 9.68 & 6.99 & \na\signo
  & 6.61 & 5.16 & \na\signo
  & \na\signo \\
Mem0
  & 38.78 & 27.13 & 67.13\signo
  & 28.64 & 21.58 & 51.15\signo
  & 48.93 & 40.51 & 55.51\signo
  & 47.65 & 38.72 & 72.93\signo
  & 61.68\signo \\
A-Mem
  & 20.76 & 14.90 & 39.79\signo
  & 9.22 & 8.81 & 18.85\signo
  & 35.40 & 31.08 & 49.91\signo
  & 33.34 & 27.58 & 54.04\signo
  & 40.70\signo \\
\addlinespace[1pt]
\rmk{locomoGate}\heroname{\approach{}}
  & 23.83 & 4.44 & 64.93\sig{**}
  & 24.94 & 5.50 & \bestpill{66.67}\sig{*}
  & 47.94 & 12.88 & \bestpill{68.99}\signo
  & 32.69 & 9.89 & 74.04\sig{***}
  & \bestpill{68.65}\sig{***} \\
\bottomrule
\end{tabular*}
\caption{Results on \texttt{LoCoMo}. J is the LLM-as-a-judge score in $[0,100]$; F1 and BLEU are lexical-overlap metrics. Green marks the best judge (J) score in each column. Stars compare \approach{} with the same-store \textsc{RAG} control.}
\label{tab:results_comparison}
\end{table*}

\begin{table}[!t]
\centering
\scriptsize
\setlength{\tabcolsep}{5pt}
\renewcommand{\arraystretch}{1.22}
\setlength{\aboverulesep}{0.2ex}
\setlength{\belowrulesep}{0.35ex}
\begin{tikzpicture}[overlay,remember picture]
  \bandrowfill{tblbandfill}{longmemTL}{\columnwidth}{longmemControls}
  \bandrowfill{tblbandfill}{longmemTL}{\columnwidth}{longmemPrior}
  \bandrowfill{tblbandfill}{longmemTL}{\columnwidth}{longmemSame}
  \spanfill{gatesoftblue}{longmemGateL}{longmemGateR}{longmemGateL}
\end{tikzpicture}%
\begin{tabular*}{\columnwidth}{
  @{}l@{\hspace{3pt}}r
  @{\extracolsep{\fill}}l@{\hspace{3pt}}r
  @{\extracolsep{\fill}}l@{\hspace{3pt}}r@{}}
\toprule
\rmk{longmemTL}\textbf{Method} & \textbf{Acc.} \up
& \textbf{Method} & \textbf{Acc.} \up
& \textbf{Method} & \textbf{Acc.} \up \\
\midrule
\tblband{6}{longmemControls}{Controls} \\
No History & 0.0\signo
& Long Context & 57.4\signo
& RAG (GTE) & 63.6\signo \\
\addlinespace[\tblbandbefore]
\tblband{6}{longmemPrior}{Prior memory systems} \\
MemoryBank & 59.6\signo
& LD-Agent & 59.2\signo
& RMM & 70.4\signo \\
\addlinespace[\tblbandbefore]
\tblband{6}{longmemSame}{Same-store comparison} \\
RAG (same store) & 69.9\signo
& \rmk{longmemGateL}\heroname{\approach{}} \textbf{(ours)}
& \bestpill{72.5}\sig{*}\rmk{longmemGateR}
& & \\
\bottomrule
\end{tabular*}
\caption{Overall accuracy on \texttt{LongMemEval}. The same-store rows
share the writer and store and differ only in their access policy. Green marks the best score. Stars compare
\approach{} with the same-store \textsc{RAG} control.}
\label{tab:longmemeval_results}
\end{table}


\subsection{E1: Does the Access Policy Improve a Fixed Memory Store?}
\label{subsec:e1_access}

E1 isolates the contribution of memory access.
We compare \approach{} with same-store \textsc{RAG} on \texttt{LoCoMo} and \texttt{LongMemEval} while holding the writer, stored memories, answer generator, and selection cap fixed and changing the access policy, including candidate reranking and utility-based admission.
Results are reported in \Cref{tab:results_comparison,tab:longmemeval_results}.

\finding{E1}{
A strong memory store does not by itself ensure that the right evidence reaches the generator. 
Holding the stored memories fixed, the access policy has a substantial independent effect on answer quality.
}

\paragraph{Changing only access improves the same store.}
On \texttt{LoCoMo}, \approach{} reaches a gain of $10.95$ judge points compared with same-store \textsc{RAG}  (\Cref{tab:results_comparison}) and improves by $2.6$ points on \texttt{LongMemEval} (\Cref{tab:longmemeval_results}).
These controlled gains show that the same memory store can support substantially different answer quality under a different access policy.
Access is therefore an independent component of memory-system quality.

\paragraph{\approach{} leads as a complete system on both benchmarks.}
On \texttt{LoCoMo}, \approach{} scores $68.65$, compared with $67.09$ for Full Context and $61.68$ for Mem0, the strongest prior memory system with a reported judge score.
On \texttt{LongMemEval}, it scores $72.5$, compared with $70.4$ for RMM, $63.6$ for the benchmark RAG baseline, $59.6$ for MemoryBank, and $59.2$ for LD-Agent (\Cref{tab:results_comparison,tab:longmemeval_results}).
Together, the controlled and complete-system comparisons show that approach{} improves answer quality through access while achieving the strongest end-to-end performance among the evaluated systems. 
This supports treating access as a primary design problem in long-term memory.

\subsection{E2: Where Does Structured Memory Utility Help?}
\label{subsec:e2_where}

\begin{figure}[t]
    \centering
    \includegraphics[width=\linewidth]{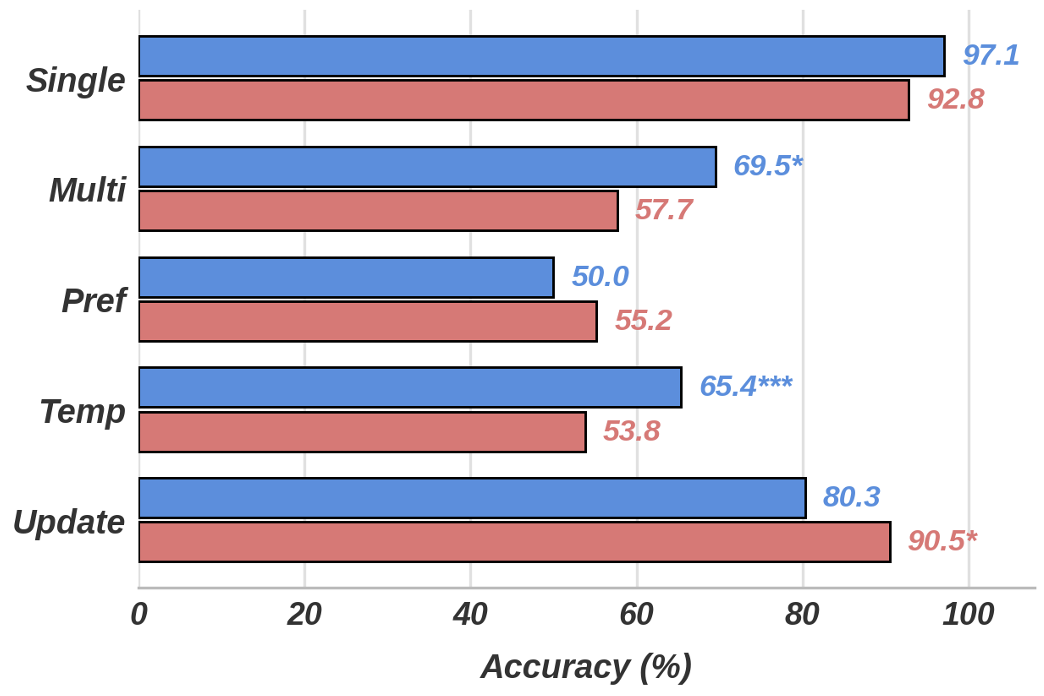}
    \caption{Per-slice judge point results for \textcolor{gateblue}{GATE} and \textcolor{ragred}{RAG} on \texttt{LongMemEval}. \textit{Single} = single-session; \textit{Multi} = multi-session; \textit{Pref} = single-session preference; \textit{Temp} = temporal reasoning; \textit{Update} = knowledge update. }
    \label{fig:per_slice_results}
\end{figure}

\begin{figure}[t]
    \centering
    \includegraphics[width=0.8\linewidth]{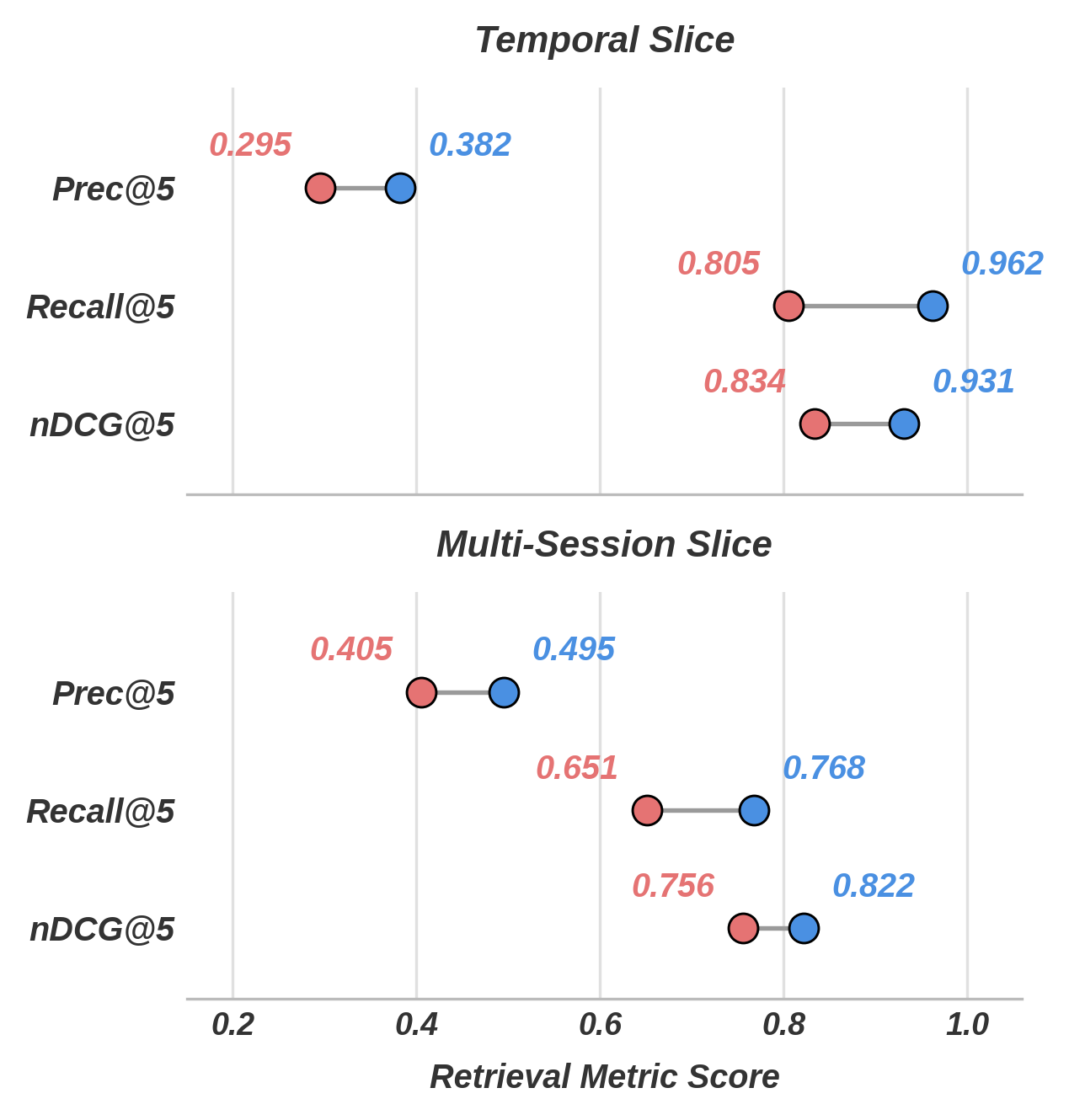}
    \caption{Human-annotated retrieval quality on \texttt{LongMemEval} (mean across two annotators, $n = 56$ questions) for \textcolor{gateblue}{GATE} and \textcolor{ragred}{RAG} on temporal and multi-session slices. Full per-annotator results and inter-annotator $\kappa$ are in \Cref{app:retrieval_quality}.}
    \label{fig:retrieval_quality}
\end{figure}

E2 explores the same-store difference by question type. 
The temporal and multi-memory slices test the conditions represented by \approach{}'s dimensions Persistence, Benefit, and Cost. 
Through human retrieval annotations we test whether the effect is already present in the selected memories before generation.
Results appear in \Cref{tab:results_comparison,fig:per_slice_results,fig:retrieval_quality}.

\finding{E2}{
Structured utility helps most when access must retain complete evidence and
exclude stale or distracting memories. 
Preference and update results expose gaps in the current signals.
}

\paragraph{\approach{} improves both target question types across benchmarks.}
On \texttt{LoCoMo}, \approach{} improves over same-store \textsc{RAG} by
$10.42$ points on multi-hop questions and $10.74$ on temporal questions.
The corresponding gains over Mem0 are $15.52$ and $13.48$ points
(\Cref{tab:results_comparison}).
On \texttt{LongMemEval}, \approach{} gains $11.77$ points on multi-session questions and $11.57$ on temporal questions over same-store \textsc{RAG} (\Cref{fig:per_slice_results}). 
Across both benchmarks, the gains extend to questions that require either several memories or a distinction between current and older evidence.
The result therefore connects the overall improvement to both access conditions targeted by the method, matching the intended role of structured utility.

\paragraph{Current approaches struggle with preference and update questions.}
\rev{On \texttt{LongMemEval}, \approach{} scores $5.17$ points lower than same-store \textsc{RAG} on preference and $10.28$ points lower on knowledge updates. These losses show that the current signals do not reliably handle all forms of changing user state. The overall gains of $10.95$ and $2.6$ points aggregate different question mixtures: gains are similar in magnitude on temporal and multi-memory slices, while the additional preference and update slices reduce the LongMemEval average. Different rubrics and question distributions prevent treating the two overall gains as directly comparable effect estimates.}
We conclude that preference and update access remain limitations of the current policy.

\paragraph{Full Context remains strong when the required fact is directly available.}
On \texttt{LoCoMo}, Full Context leads on single-hop and open-domain questions, scoring $76.25$ and $87.31$.
Its temporal score falls to $47.42$, compared with $68.99$ for \approach{} (\Cref{tab:results_comparison}). 
Unfiltered history can therefore remain effective for direct factual access. 
Its weakness on temporal questions shows the value of selection when the dialogue contains competing evidence from different points in time.

\paragraph{Access improves the evidence set before generation.}
On \texttt{LongMemEval}-temporal, \approach{} raises Recall@5 by $15.7$ points, nDCG@5 by $9.7$, and Precision@5 by $8.7$ over same-store \textsc{RAG}. 
On multi-session questions, Recall@5 rises by $11.7$ points and nDCG@5 by $6.6$ (\Cref{fig:retrieval_quality,app:retrieval_quality}). 
We conclude that \approach{} produces a better top-5 evidence set than same-store \textsc{RAG} on both slices.
Higher Precision@5 indicates that fewer irrelevant memories occupy the
five slots, higher Recall@5 shows that more required memories are present, and higher nDCG@5 means that those memories appear earlier.
The recall improvement is especially important on multi-session questions, where the answer depends on several memories being retrieved together. 
Because these differences are measured before generation, they show that \approach{} improves the evidence available to the generator and help explain its higher answer scores.

\subsection{E3: Does the Access Gain Transfer Beyond the Main Setup?}
\label{subsec:e3_transfer}

E3 tests whether the access policy transfers to a different memory
architecture.
We replace \approach{}'s writer and store with A-Mem and compare utility admission with A-Mem's cosine access. 
Results appear in \Cref{app:transfer_amem}.

\finding{E3}{
\approach{} transfers without training to a structurally different memory store.
}

\paragraph{Utility-based admission transfers to A-Mem's store.}
Applying \approach{} to A-Mem's store raises the overall judge score from
$36.47$ under cosine access to $52.87$ (\Cref{tab:ablation_amem,app:transfer_amem}). 
A-Mem organizes memories through LLM-generated keywords, contextual tags, and agentic links instead of \approach{}'s typed metadata.
The gain therefore supports transfer to a structurally different memory architecture without retraining.


\rev{\paragraph{Inference cost and latency.}
At the measured configuration, GATE uses four LLM calls and costs \$1.39 per 1,000 questions, versus one call and \$0.13 for same-store RAG, excluding writing costs. The rebuttal reports approximately 8.0\,s per question with serial GATE execution versus 1.3\,s for RAG. These measurements make the trade-off material for interactive use: the same-store quality gains require additional inference time. Stage timings and the assumptions behind a possible parallel schedule appear in \Cref{app:cost_breakdown}.}

\section{Ablations} \label{sec:ablations}

We run four ablations on \texttt{LoCoMo} and a backbone-model transfer.
We highlight here the observations and report full results in \Cref{app:ablations}. 

\paragraph{Utility terms address distinct failure modes.}
We disable Persistence, Benefit, and Cost one at a time by setting $P_i=1$, $B_i=1$, or $C_i=0$.
Removing Persistence reduces the temporal score by 7.78 points, removing Benefit reduces single-hop by 18.03 and multi-hop by 21.02 points, and removing Cost affects every slice, reducing single-hop by 41.13 points (\Cref{fig:ablation_study,app:term_ablation}). 
The temporal loss is consistent with Persistence tracking whether evidence remains valid. 
The Benefit losses show that user value helps distinguish plausible memories.
Cost contributes across question types by controlling query-conditioned
inclusion harm.


\definecolor{ablationfull}{HTML}{3274A1}
\definecolor{ablationpersistence}{HTML}{587493}
\definecolor{ablationbenefit}{HTML}{A5652A}
\definecolor{ablationcost}{HTML}{C13D3E}

\newcommand{\ablationfullname}{\textcolor{ablationfull}{\approach{}}}
\newcommand{\ablationpersistenceName}{\textcolor{ablationpersistence}{w/o Persistence}}
\newcommand{\ablationbenefitName}{\textcolor{ablationbenefit}{w/o Benefit}}
\newcommand{\ablationcostName}{\textcolor{ablationcost}{w/o Cost}}

\begin{figure}[t]
    \centering
    \includegraphics[width=\linewidth]{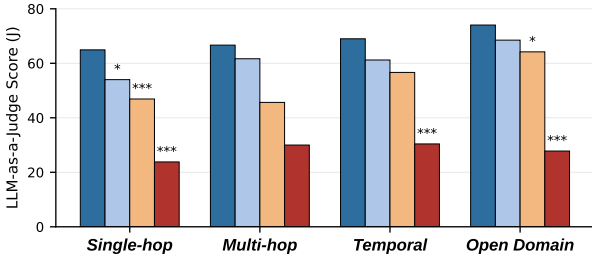}
    \caption{Judge scores on \texttt{LoCoMo} for ablations
    \ablationfullname, \ablationpersistenceName, \ablationbenefitName, and
    \ablationcostName.}
    \label{fig:ablation_study}
    
\end{figure}

\paragraph{Persistence needs history and memory-type dynamics.}
Replacing Persistence with exponential decay \citep{ZhongGGY24} removes its stability and re-confirmation features, lowering the temporal score by $11.52$ points.
Sharing one weight vector across identity facts, preferences, and events removes their distinct temporal dynamics and lowers the score by
$9.11$ points (\Cref{tab:ablation_persistence} in \Cref{app:ablation_persistence}). 
Temporal validity therefore depends on both re-confirmation history and memory type.

\paragraph{Benefit needs importance and user relevance.}
With the contradiction gate fixed, removing importance lowers single-hop by $13.44$ points, and removing user relevance lowers multi-hop by $13.81$ points (\Cref{tab:ablation_benefit} in \Cref{app:ablation_benefit}). 
Importance prioritizes high-value facts. 
User relevance distinguishes which memories matter to the user, so the two factors contribute different information.

\begin{table}[t]
\centering
\small
\setlength{\tabcolsep}{5pt}
\renewcommand{\arraystretch}{1.22}
\setlength{\aboverulesep}{0.2ex}
\setlength{\belowrulesep}{0.35ex}
\begin{tikzpicture}[overlay,remember picture]
  \rowfill{gatesoftblue}{attrTL}{\columnwidth}{attrGate}
\end{tikzpicture}%
\begin{tabular*}{\columnwidth}{@{}l@{\extracolsep{\fill}}r@{}}
\toprule
\textbf{Access policy} & \textbf{Judge} \up \\
\midrule
RAG: cosine top-$K$            & 57.70\sig{***} \\
LLM re-rank, top-$K$           & 61.69\sig{\dagger} \\
\rmk{attrGate}\heroname{\approach{}}: utility-based admission
(Eq.~\ref{eq:utility_itemwise}) & \bestpill{68.65}\signo \\
\addlinespace[1pt]

\bottomrule
\end{tabular*}
\caption{Attributing the same-store gain on \texttt{LoCoMo}. 
Green marks the best score, asterisks compare each alternative with \approach{}.}
\label{tab:attribution}
\end{table}

\paragraph{Utility-based admission adds beyond LLM reranking.}
We hold the LLM reranker and its candidate pool fixed and replace utility-based admission with top-$K$ selection.
\rev{LLM reranking scores 61.69; the reported cosine reference in this attribution table is 57.70.}
Utility-based admission adds 6.96 points on the shared filtered pool
(\Cref{tab:attribution}).
LLM reranking and final admission therefore both contribute to the full access gain.

\paragraph{The access gain persists across generator backbones.}
Replacing \texttt{gpt-5-mini} with Gemini-2.5-Pro \cite{comanici2025gemini} preserves the same-store advantage.
\approach{} scores $65.35$, compared with $55.17$ for same-store \textsc{RAG}.
This $10.18$-point gain is similar to the $10.95$-point main result
(\Cref{tab:backbone_transfer,app:backbone}).
\rev{We additionally evaluate \approach{} with Qwen on 30 questions per slice.
Judge scores are $67$ on single-hop, $63$ on multi-hop, $66$ on temporal, and $54$ on open-domain questions.
The first three scores are close to the corresponding \texttt{gpt-5-mini} results, while open-domain performance is substantially lower
(\Cref{tab:qwen_backbone}).}

\section{Conclusion} \label{sec:conclusion}

The practical question behind this paper is simple: Which stored memories should a dialogue agent place in the prompt? 
Our answer is that access should depend on whether a memory remains valid, carries longer-term value for the user, \rev{and is applicable to the current request, using situational relevance as a proxy for potential inclusion harm.}
\approach{} represents these requirements through the dimensions Persistence, Benefit, and Cost and uses their utility score to admit memories before generation.
The gains concentrated on temporal and multi-memory questions, where the policy must exclude stale or distracting evidence while preserving a complete evidence set.
Same-store comparisons showed that changing the access policy improves memory-grounded answer quality independently of memory construction.
Retrieval annotations located the improvement in the evidence selected before generation.
Ablations showed that the three utility terms address individual failures, while \rev{the policy improves an A-Mem store without retraining.}
Together, these results support treating memory access as a distinct design problem in dialogue systems.
More broadly, we gave memory-augmented dialogue systems an explicit retrieval policy that can control which aspects about a user inform a response.

\section*{Limitations} \label{sec:limitations}

The evaluation of \approach{} focuses on \texttt{LoCoMo}
\citep{maharana_evaluating_2024} and \texttt{LongMemEval} \citep{wu_longmemeval_2025}. 
We select these datasets because both provide multi-session histories and questions that stress stale or competing memories. 
Further, the same-store gain on both benchmarks provides evidence beyond a single corpus.
Other languages and deployment domains remain outside this scope due to restricted publicly available data.

approach{} relies on LLM-produced $\textsc{URel}$ and $\textsc{SRel}$ scores and writer metadata, including fact types, importance priors, and contradiction links.
End-to-end ablations establish their usefulness within the tested pipeline but do not directly measure each signal's accuracy.
The Gemini comparison supports transfer between two tested answer backbones, though weaker or poorly calibrated models may produce less reliable admission decisions.

The computational requirements of \approach{} represent another limitation \Cref{app:compute}.
While quality improvements justify this trade-off, LLM reranking and user-relevance scoring may limit resource-constrained
deployment.
Candidate narrowing and batched scoring can reduce this overhead.

\section*{Acknowledgements}
This work was supported by the Lower Saxony Ministry of Science and Culture and the VW Foundation.




\bibliography{custom,bib/references}

\appendix

\section{Open Resources, Datasets, and Licensing} \label{app:resources}

\subsection{Repository \& License}
\label{app:repository}

\approach{} and the code related to the project are available at \url{https://github.com/FKIRSTE/eacl2027-Dialogue-Memory} under the MIT license.

\subsection{Datasets \& Licensing}
\label{app:datasets}

We evaluate on the two public benchmarks \texttt{LoCoMo} and \texttt{LongMemEval} summarized in \Cref{tab:datasets}.
Both are distributed by their original authors with downloadable splits.
We use the released splits without modification.
The questions, gold answers, and gold evidence chains for both benchmarks are released by the original authors.
Per-slice statistics are in \Cref{tab:dataset_stats}.

\subsection{Reproducibility}
\label{app:reproducibility}

All inference is run through commercial APIs (\Cref{app:model_specs}); no model weights are released. Per-seed predictions, and judge outputs are released alongside the code so every reported number can be regenerated from the released artifacts and the published API snapshots. Hyperparameter calibration uses only \texttt{LoCoMo} development data (\Cref{app:hyperparameters}); \texttt{LongMemEval} is evaluated zero-shot under the same settings.

\begin{table}[t]
\centering
\scriptsize
\setlength{\tabcolsep}{3pt}
\renewcommand{\arraystretch}{1.22}
\setlength{\aboverulesep}{0.2ex}
\setlength{\belowrulesep}{0.35ex}
\begin{tabular*}{\columnwidth}{
  @{}l
  @{\extracolsep{\fill}}l
  @{\extracolsep{\fill}}r
  @{\extracolsep{\fill}}l@{}}
\toprule
\textbf{Dataset}
& \textbf{License} & \textbf{N} & \textbf{Setting} \\
\midrule
\texttt{LoCoMo}      & CC BY-NC 4.0 & 10  & human--human, open-domain \\
\texttt{LongMemEval} & MIT           & 500 & human--AI assistant \\
\bottomrule
\end{tabular*}
\caption{Dataset licenses and scope
\citep{maharana_evaluating_2024,wu_longmemeval_2025}. N is the number of
evaluated dialogues; Setting combines source and domain. Per-slice statistics
appear in \Cref{tab:dataset_stats}.}
\label{tab:datasets}
\end{table}

\section{Experimental Setup Details} \label{app:implementation}

\subsection{Dataset Statistics}
\label{app:dataset_statistics}

\begin{table}[t]
\centering
\scriptsize
\setlength{\tabcolsep}{3pt}
\renewcommand{\arraystretch}{1.22}
\setlength{\aboverulesep}{0.2ex}
\setlength{\belowrulesep}{0.35ex}
\begin{tikzpicture}[overlay,remember picture]
  \spanfill{tblhead}{statsLocomoL}{statsLocomoR}{statsLocomoL}
  \spanfill{tblhead}{statsLongmemL}{statsLongmemR}{statsLongmemL}
\end{tikzpicture}%
\begin{tabular*}{\columnwidth}{
  @{}l
  @{\extracolsep{\fill}}r@{\hspace{7pt}}
  @{\extracolsep{\fill}}r@{\hspace{7pt}}}
\toprule
& \multicolumn{1}{c}{\rmk{statsLocomoL}\hfill
  \textbf{\texttt{LoCoMo}}\hfill\rmk{statsLocomoR}}
& \multicolumn{1}{c}{\rmk{statsLongmemL}\hfill
  \textbf{\texttt{LongMemEval}}\hfill\rmk{statsLongmemR}} \\
\midrule
Source          & human--human       & human--AI \\
Dialogues       & 10                 & 500 \\
Sessions/dial.  & 27.2 avg.\ (19--32) & 47.7 avg.\ (38--62) \\
Turns/dial.     & 588 avg.\ (369--689) & 494 avg.\ (396--616) \\
Q/dialogue      & 199 avg.\ (105--260) & 1 \\
\# slices       & 4                  & 5 \\
\bottomrule
\end{tabular*}
\caption{Dataset statistics computed from the released files. \texttt{LoCoMo}
contains 1{,}986 questions across 10 dialogues; excluding its adversarial
category leaves 1{,}540 questions on four evaluated slices.
\texttt{LongMemEval} contains 500 one-question instances across five slices.}
\label{tab:dataset_stats}
\end{table}

\Cref{tab:dataset_stats} outlines the structural profiles and scale of the two long-term conversational datasets used in our experiments. These benchmarks present highly distinct dialogue dynamics that comprehensively challenge our access policy. \texttt{LoCoMo} models dense, multi-turn human–human interactions distributed across a concentrated pool of 10 long-range dialogues. Each dialogue spans an average of 27.2 sessions and 588 turns, evaluating memory recall continuously with an average of 199 questions per dialogue thread. Crucially, our evaluation on \texttt{LoCoMo} excludes its adversarial category, preserving a clean testbed of 1,540 total questions across four core slices: single-hop, multi-hop, temporal, and open-domain retrieval.  

Conversely, \texttt{LongMemEval} shifts the focus to a human–AI interaction paradigm evaluated across a wide horizontal distribution of 500 unique dialogues. While these sessions feature fewer total turns per dialogue (494 on average) , they accumulate over a significantly higher session density, averaging 47.7 interactive sessions per dialogue tree. In further contrast to \texttt{LoCoMo}, each independent dialogue instance in \texttt{LongMemEval} targets exactly one targeted evaluation query , totaling 500 evaluation instances across five functional slices: single-session, multi-session, user preference, temporal reasoning, and state-based knowledge updates. Together, the architectural differences between these two datasets ensure that \approach{} is robustly tested against varying lengths, interaction types, and query densities.

\subsection{Implementation}
\label{app:implementation_stack}

\approach{} is implemented in Python. All LLM calls go through a single API wrapper with retry-on-error, structured-output validation against the JSON schema expected by each module (writer extractor, fact classifier, importance scorer, user-profile extractor, $\textsc{URel}$, $\textsc{SRel}$, reasoning synthesizer, answer generator, and judge), and a shared embedding cache to avoid recomputing $e_i$ across runs. The memory store is a typed JSON object indexed by user and conversation, paired with a FAISS \texttt{IndexFlatIP} over L2-normalized embeddings; linked-memory neighbors are tracked per memory and expanded at retrieval time (\Cref{sec:operationalization}). Per-turn writer outputs (semantic type, $I_i$, contradiction links) are cached as metadata $\eta_i$ so that read-time work touches metadata only.

\subsection{Model Specs}
\label{app:model_specs}

We use three LLM endpoints across the paper: a generator backbone, an embedding model, and a judge backbone drawn from a different model family from the generator to mitigate self-preference bias. \Cref{tab:models} lists the snapshots.

\begin{table}[h]
\centering
\footnotesize
\setlength{\tabcolsep}{4pt}
\renewcommand{\arraystretch}{1.1}
\begin{tabular}{@{}lll@{}}
\toprule
\textbf{Model} & \textbf{Snapshot} & \textbf{Provider} \\
\midrule
\texttt{gpt-5-mini}        & \texttt{2024-02-01} & Azure OpenAI \\
\texttt{all-MiniLM-L6-v2}  & local (384d)        & HuggingFace  \\
Claude Opus 4.7  & \texttt{2026-04-16}     & Anthropic    \\
Gemini 2.5 Pro   & \texttt{2025-06-17}   & Google       \\
\bottomrule
\end{tabular}
\caption{Model snapshots and providers. \texttt{gpt-5-mini} is the shared backbone for the generator, the writer-side scorers (fact classifier, importance prior, user-profile extractor), and the access-policy scorers ($\textsc{URel}$, $\textsc{SRel}$), so the gain we attribute to the access policy is not confounded by scorer-vs-generator family mismatch. \texttt{all-MiniLM-L6-v2} is a 384-dim local sentence-transformer used for ANN retrieval. \texttt{Claude Opus 4.7} is the main LLM-as-a-judge and \texttt{Gemini 2.5 Pro} is used for answer backbone transfer in \Cref{app:backbone}.}
\label{tab:models}
\end{table}

Decoding parameters are held fixed across systems and conditions: temperature $T=1.0$ for the generator and for every LLM scorer, top-$p = 1.0$, frequency and presence penalties $= 0.0$. The robustness judge uses the same temperature.

\begin{table}[t]
\centering
\scriptsize
\setlength{\tabcolsep}{3pt}
\renewcommand{\arraystretch}{1.22}
\setlength{\aboverulesep}{0.2ex}
\setlength{\belowrulesep}{0.35ex}
\begin{tabular*}{\columnwidth}{
  @{}l@{\hspace{3pt}}r
  @{\extracolsep{\fill}}l@{\hspace{3pt}}r@{}}
\toprule
\textbf{Setting} & \textbf{Value}
& \textbf{Setting} & \textbf{Value} \\
\midrule
ANN top-$k$ ($k_{\text{ann}}$)            & 50
& Selected-set cap $K$                     & 5 \\
Narrowing top-$k$ ($k_{\text{narrow}}$)   & 25
& Cost weight $\lambda_C$                  & 1.5 \\
Post-rerank top-$k$ ($k_{\text{rerank}}$) & 20
& Reinforcement decay $\gamma$             & 1.0 \\
\bottomrule
\end{tabular*}
\caption{Global hyperparameters fixed across memory types and experiments.}
\label{tab:hyperparams_global}
\end{table}

\begin{table}[t]
\centering
\scriptsize
\setlength{\tabcolsep}{3pt}
\renewcommand{\arraystretch}{1.22}
\setlength{\aboverulesep}{0.2ex}
\setlength{\belowrulesep}{0.35ex}
\begin{tabular*}{\columnwidth}{
  @{}l
  @{\extracolsep{\fill}}r
  @{\extracolsep{\fill}}r
  @{\extracolsep{\fill}}r@{\hspace{5pt}}}
\toprule
\textbf{Weight}
& \multicolumn{1}{c}{\textbf{Identity}}
& \multicolumn{1}{c}{\textbf{Preference}}
& \multicolumn{1}{c}{\textbf{Event}} \\
\midrule
Bias $w_0$          & 1.0 & 1.2 & 1.5 \\
Recency $w_1$       & $-0.2$ & $-0.38$ & $-0.3$ \\
Stability $w_2$     & 1.2 & 0.6 & 0.2 \\
Reinforcement $w_3$ & 0.4 & 0.3 & 0.1 \\
\bottomrule
\end{tabular*}
\caption{Type-specific Persistence weights $\mathbf{w}_c =
(w_0,w_1,w_2,w_3)_c$, fit on held-out \texttt{LoCoMo} dialogues.}
\label{tab:hyperparams_weights}
\end{table}

\subsection{Hyperparameters}
\label{app:hyperparameters}

\begin{figure}[t]
\centering
        \includegraphics[width=\linewidth]{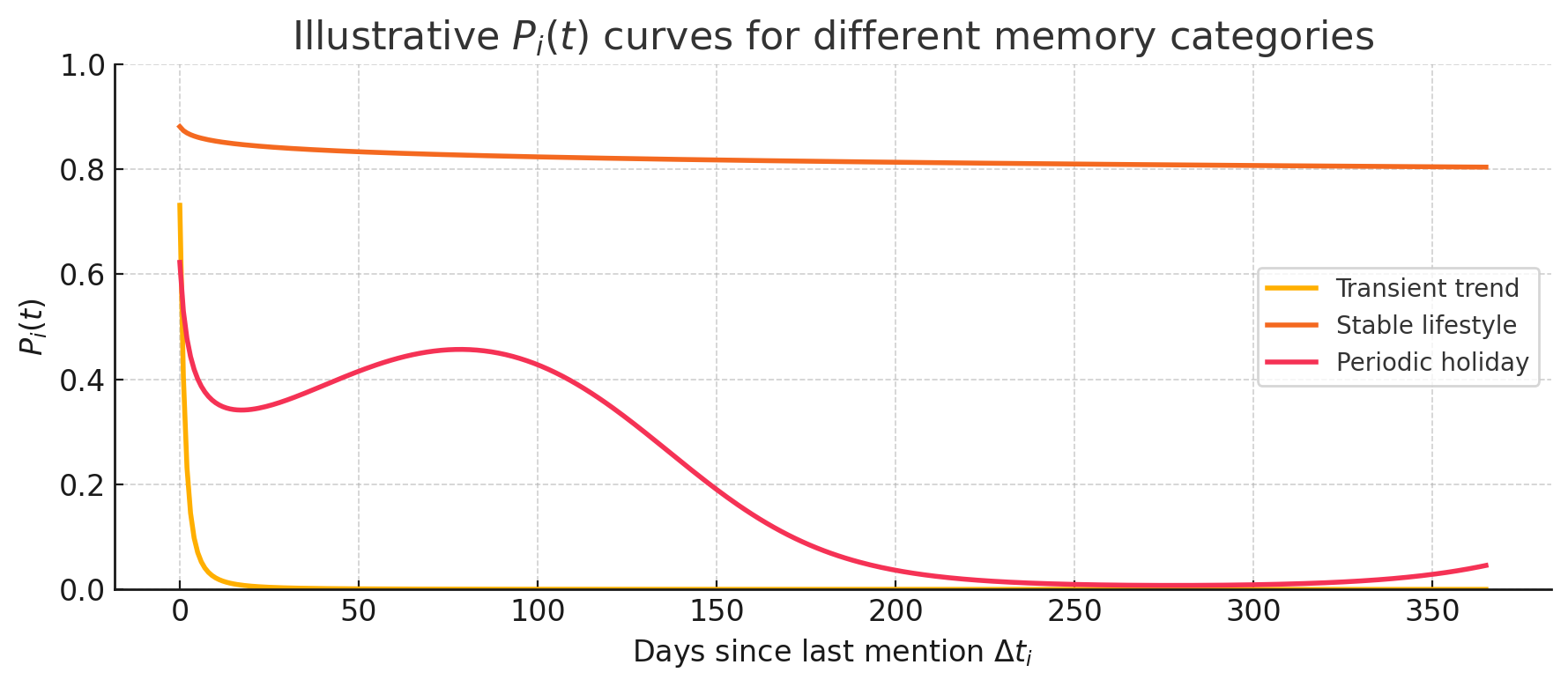}
        \caption{Persistence Function depending on the information type
        \textcolor{stablelifestyle}{identity},
        \textcolor{periodichol}{preference}
        and
        \textcolor{transienttrend}{event}. \Cref{app:hyperparameters}; \Cref{tab:hyperparams_weights}.}
        \label{fig:net_utility_identity}

\label{fig:persistence_dynamics}
\end{figure}

\Cref{tab:hyperparams_global} lists the hyperparameters used in the main experiments.
\approach{} operates as a training-free inference policy in the sense that it requires no gradient updates, backpropagation, or fine-tuning of language model parameters. To capture the distinct temporal dynamics of different fact types (e.g., enduring identity traits versus transient events), we calibrate a set of four interpretable heuristic policy weights $w_0, w_1, w_2, w_3$ once on a development split of \texttt{LoCoMo} (40\% of dialogues). Crucially, these calibrated policy parameters are transferred zero-shot to \texttt{LongMemEval} without re-tuning or dataset-specific adaptation. This demonstrates that the utility proxy generalizes across distinct dialogue domains without relying on dataset-dependent parameter fitting. The temporal effects are visualized in \Cref{fig:persistence_dynamics}. The bias $w_0$ is set to 1.0, 1.2, and 1.5 for each category respectively. The cost weight $\lambda_C = 1.5$, the reinforcement decay $\gamma = 1.0$, and the four retrieval-stage cutoffs ($k_{\text{ann}}, k_{\text{narrow}}, k_{\text{rerank}}, K$) are fixed up-front from the deployed pipeline and not tuned per dataset.

\subsection{Baseline configurations}
\label{app:baseline_configs}

\Cref{tab:baseline_configs} lists the per-baseline configuration. All systems share the same generator backbone, embedding model, and selection cap $K=5$; differences are in the writer, the candidate pool, and the access policy.

\begin{table*}[t]
\centering
\footnotesize
\setlength{\tabcolsep}{4pt}
\renewcommand{\arraystretch}{1.22}
\setlength{\aboverulesep}{0.2ex}
\setlength{\belowrulesep}{0.35ex}
\begin{tikzpicture}[overlay,remember picture]
  \bandrowfill{tblbandfill}{basecfgTL}{\textwidth}{basecfgControls}
  \bandrowfill{tblbandfill}{basecfgTL}{\textwidth}{basecfgBundled}
  \bandrowfill{tblbandfill}{basecfgTL}{\textwidth}{basecfgAccess}
  \bandrowfill{tblbandfill}{basecfgTL}{\textwidth}{basecfgSame}
  \rowfill{gatesoftblue}{basecfgTL}{\textwidth}{basecfgGate}
\end{tikzpicture}%
\begin{tabular*}{\textwidth}{
  @{}l@{\hspace{8pt}}l
  @{\extracolsep{\fill}}l@{}}
\toprule
\rmk{basecfgTL}\textbf{System}
& \textbf{Writer / store} & \textbf{Access policy} \\
\midrule
\tblband{3}{basecfgControls}{Controls} \\
No Context     & none                            & none \\
Full Context   & raw turns                       & all turns in window \\
\addlinespace[\tblbandbefore]
\tblband{3}{basecfgBundled}{Bundled-writer systems} \\
MemoryBank \citep{ZhongGGY24}    & Ebbinghaus-decay store      & similarity over decayed scores \\
Mem0 \citep{ChhikaraKAS25a}      & graph w/ \textsc{add}/\textsc{update}/\textsc{delete} & cosine over graph nodes \\
A-Mem \citep{xu_-mem_2025}       & self-organizing knowledge network & cosine top-$K$ \\
\addlinespace[\tblbandbefore]
\tblband{3}{basecfgAccess}{Access-stage prior work} \\
LD-Agent \citep{li_hello_2025}   & per-session episodic store  & similarity $+$ topic overlap $+$ time decay \\
RMM \citep{tan_prospect_2025}    & topic representations       & RL-trained reranker \\
\addlinespace[\tblbandbefore]
\tblband{3}{basecfgSame}{Same-store comparison} \\
\textsc{RAG} (same store) & \approach{}'s writer & cosine top-$K$ \\
\rmk{basecfgGate}\heroname{\approach{}}
& \approach{}'s writer
& utility-based admission (Eq.~\eqref{eq:utility_itemwise}) \\
\bottomrule
\end{tabular*}
\caption{Baseline configurations. The final block fixes \approach{}'s writer
and store and varies only the access policy. Prior systems retain their native
memory architecture. Blue marks \approach{}.}
\label{tab:baseline_configs}
\end{table*}

\subsection{Scorer prompts}
\label{app:scorer_prompts}

The full $\textsc{URel}$ and $\textsc{SRel}$ scorer prompts, together with the writer-side metadata scorers (fact classifier, importance prior, user-profile extractor), are reproduced verbatim in \Cref{app:prompts}.

\subsection{Judge prompt}
\label{app:judge_prompt}

The LLM judge is Claude Opus 4.7. It returns a binary correctness label (\texttt{0}/\texttt{1}) per item, averaged across the slice. To ensure fair comparison with prior work, we adopt the judge prompt of each source benchmark: for \texttt{LoCoMo} we use the topic-tolerant rubric introduced by Mem0 \citep{ChhikaraKAS25a}, and for \texttt{LongMemEval} we use the stricter completeness rubric from RMM \citep{tan_prospect_2025, wu_longmemeval_2025}. Both judge prompts are reproduced in \Cref{app:prompts}.

\subsection{Memory extraction pipeline}
\label{app:writer}

The extraction module runs once per turn at write time. It segments the turn into atomic propositions using the fact extractor (\Cref{prompt:fact-extractor}). Each proposition is classified by semantic type into one of three categories via the fact classifier (\Cref{prompt:writer-meta}): \emph{identity} (durable user attributes), \emph{preference} (transient user choices), and \emph{event} (time-bounded occurrences). Each category has its own half-life $\tau_{c}$ and stability prior $\kappa_c$. An importance prior $I_i$ is assigned by the importance scorer (\Cref{prompt:writer-meta}) as a single float in $[0,1]$. Contradiction links are detected by retrieving the $k=20$ nearest stored memories of compatible type and asking the LLM to label each as \emph{supports} / \emph{contradicts} / \emph{independent}; \emph{contradicts} labels seed the $\mathcal{K}_i$ set and contribute to $\phi^{\text{contra}}$. The persistent user profile $u_t$ is updated incrementally from new \emph{identity} and \emph{preference} memories using the user-profile extractor (\Cref{prompt:writer-meta}). All extractor outputs are cached as metadata $\eta_i$ so that read-time work in \approach{} touches metadata only and avoids re-extraction.

\subsection{Significance Testing}
\label{app:significance}
We assess significance with a paired bootstrap over the per-question judge
scores. For a comparison between two systems $A$ and $B$, we align their outputs
on the shared question set so that each question $i$ contributes a matched pair
$(s^{A}_{i}, s^{B}_{i})$ and a per-question difference $d_i = s^{A}_{i} -
s^{B}_{i}$. We resample the $n$ questions with replacement $N = 10{,}000$ times,
recomputing the mean difference on each resample to obtain its sampling
distribution. The $95\%$ confidence interval is the $2.5$th--$97.5$th percentile
of that distribution, and the two-sided $p$-value is the fraction of resamples
whose mean difference, after centring under the null $H_0\!:\ \mathbb{E}[d]=0$,
is at least as extreme as the observed difference. Resampling is over questions
only, so the intervals quantify question-level sampling uncertainty under a fixed
evaluation run; the bootstrap seed is fixed for reproducibility. For the binary
judge labels we corroborate the bootstrap with McNemar's test over the discordant
(win/loss) pairs, which tests the same comparison through the head-to-head win
split rather than the mean.
 
\paragraph{Reporting conventions.}
Markers denote ${}^{*}p<.05$, ${}^{**}p<.01$, ${}^{***}p<.001$, and
${}^{\dagger}p<.10$ for the test and reference named in each caption.
Ablation markers compare each removed-term variant with \approach{} (full).
Main-table markers compare \approach{} with the same-store baseline.
 
\paragraph{Small slices.}
A significance verdict requires enough questions for the test to have power, and
some benchmark slices are too small to support one. The multi-hop slice contains
only $n = 96$ questions in the released split, which yields too few discordant
win/loss pairs for a stable estimate; we therefore report no marker on it. The
absence of a star on such a slice reflects the limited sample size fixed by the
benchmark, not evidence that the systems are equivalent, and results on that
slice should be read as indicative rather than confirmatory.

\section{Human Evaluation Protocols} \label{app:human_eval}

\subsection{Human Evaluation Protocol}
\label{app:human_eval}

This appendix describes the human validation protocol used to calibrate the LLM-as-a-judge correctness rubric against human annotators, referenced from \Cref{sec:setup_rewrite}.

\begin{table*}[t]
\centering
\footnotesize
\setlength{\tabcolsep}{4pt}
\renewcommand{\arraystretch}{1.22}
\setlength{\aboverulesep}{0.2ex}
\setlength{\belowrulesep}{0.35ex}
\begin{tikzpicture}[overlay,remember picture]
  \spanfill{tblbandfill}{iaaJudgeL}{iaaJudgeR}{iaaJudgeL}
  \spanfill{tblbandfill}{iaaHumanL}{iaaHumanR}{iaaHumanL}
  \bandrowfill{tblbandfill}{iaaSliceTL}{0.86\textwidth}{iaaSliceLocomo}
  \bandrowfill{tblbandfill}{iaaSliceTL}{0.86\textwidth}{iaaSliceLongmem}
\end{tikzpicture}%
\begin{tabular*}{0.86\textwidth}{@{}l@{\extracolsep{\fill}}rrrr@{}}
\toprule
\rmk{iaaSliceTL}
& \multicolumn{2}{c}{\rmk{iaaJudgeL}\hfill\textbf{Judge--human $\kappa$} \up\hfill\rmk{iaaJudgeR}}
& \multicolumn{1}{c}{\rmk{iaaHumanL}\hfill\textbf{Inter-annotator $\kappa$} \up\hfill\rmk{iaaHumanR}}
& \\
\cmidrule(lr){2-3}\cmidrule(lr){4-4}
\textbf{Slice} & \textbf{Ann.~1} & \textbf{Ann.~2}
  & \textbf{Ann.~1 vs.\ Ann.~2} & \textbf{$n$} \\
\midrule
\tblband{5}{iaaSliceLocomo}{\texttt{LoCoMo}} \\
Single-hop  & 0.965 & 0.965 & 1.000 & 57 \\
Multi-hop   & 1.000 & 1.000 & 1.000 & 57 \\
Temporal    & 0.903 & 0.857 & 0.953 & 45 \\
Open-domain & 0.924 & 0.924 & 1.000 & 79 \\
\addlinespace[\tblbandbefore]
\tblband{5}{iaaSliceLongmem}{\texttt{LongMemEval}} \\
Single        & 1.000 & 1.000 & 1.000 & 42 \\
Multi-session & 0.964 & 0.964 & 0.964 & 56 \\
Preference    & 0.275 & 0.226 & 0.989\textcolor{gatemuted}{\textsuperscript{*}} & 29 \\
Temporal      & 0.965 & 0.965 & 1.000 & 57 \\
Update        & 1.000 & 1.000 & 1.000 & 44 \\
\bottomrule
\end{tabular*}
\caption{Per-slice judge--human and inter-annotator agreement. Values are
Cohen's $\kappa$, and $n$ is the slice sample size. $^*$The preference marker
denotes high inter-annotator agreement despite lower judge--human agreement.}
\label{tab:iaa_slice}
\end{table*}

\begin{table}[h]
\centering
\footnotesize
\setlength{\tabcolsep}{4pt}
\renewcommand{\arraystretch}{1.22}
\setlength{\aboverulesep}{0.2ex}
\setlength{\belowrulesep}{0.35ex}
\begin{tikzpicture}[overlay,remember picture]
  \bandrowfill{tblbandfill}{iaaOverallTL}{\columnwidth}{iaaOverallLocomo}
  \bandrowfill{tblbandfill}{iaaOverallTL}{\columnwidth}{iaaOverallLongmem}
\end{tikzpicture}%
\begin{tabular*}{\columnwidth}{@{}l@{\extracolsep{\fill}}rr@{}}
\toprule
\rmk{iaaOverallTL}\textbf{Comparison}
  & \textbf{$\kappa$} \up & \textbf{$n$} \\
\midrule
\tblband{3}{iaaOverallLocomo}{\texttt{LoCoMo}} \\
Ann.~1 vs.\ Judge & 0.949 & 238 \\
Ann.~2 vs.\ Judge & 0.940 & 238 \\
Ann.~1 vs.\ Ann.~2 & 0.992 & 238 \\
\addlinespace[\tblbandbefore]
\tblband{3}{iaaOverallLongmem}{\texttt{LongMemEval}} \\
Ann.~1 vs.\ Judge & 0.854 & 228 \\
Ann.~2 vs.\ Judge & 0.843 & 228 \\
Ann.~1 vs.\ Ann.~2 & 0.989 & 228 \\
\bottomrule
\end{tabular*}
\caption{Overall judge--human and inter-annotator agreement on the validation
subsets. Values are Cohen's $\kappa$, and $n$ is the number of annotated
responses.}
\label{tab:iaa_overall}
\end{table}

\paragraph{Annotator recruitment.}
Two trained annotators with demonstrated English proficiency and academic
background in NLP or dialogue systems assessed a stratified subset of
(question, gold answer, generated answer) triples from both benchmarks.
Annotators provided written consent for their anonymised annotations to be
used in this work. Compensation was at or above the local research-assistant
hourly rate.

\paragraph{Annotation task.}
For \texttt{LongMemEval}, both annotators independently assigned a binary
correctness label per generated answer following the same completeness rubric
used by the judge \citep{wu_longmemeval_2025}: an answer is correct if it
contains or directly matches the gold answer, and incorrect if it provides only
a partial answer or omits essential information. For \texttt{LoCoMo}, both
annotators recorded whether they agreed or disagreed with the judge's binary
verdict, following the topic-tolerant rubric of \citet{ChhikaraKAS25a}. The
two protocols differ because the \texttt{LoCoMo} rubric requires familiarity
with the full dialogue context to assign a reliable independent label; the
agree/disagree format constrains the task to a reviewable scope while still
validating the judge's decisions. Annotators were blind to the judge's label
and to each other's responses throughout the primary pass.

\paragraph{Quality control.}
Annotators completed a calibration pass on a held-out sample before the
primary pass, with disagreements reviewed by a senior adjudicator. Boundary
cases from the calibration pass were folded back into the rubric guidance
before the primary pass began.

\paragraph{Sample sizes.}
Per-slice sample sizes were determined by a 95\% confidence interval and a
10\% error margin applied to each slice's population independently, yielding
$n=238$ for \texttt{LoCoMo} and $n=228$ for \texttt{LongMemEval} with balanced
per-slice coverage.

\subsection{Inter-Annotator and Judge--Human Agreement}
\label{app:iaa}

We measure agreement with Cohen's $\kappa$ between the two annotators and
between each annotator and the LLM judge. \Cref{tab:iaa_overall} reports
overall $\kappa$ per benchmark and \Cref{tab:iaa_slice} breaks it down by
slice.

On \texttt{LoCoMo}, the two annotators show near-perfect agreement with each
other ($\kappa = 0.992$) and strong agreement with the judge ($\kappa = 0.949$
and $\kappa = 0.940$). Of the 238 items, the annotators disagreed with the
judge on only 6 and 7 items respectively, and on 6 of those 7 items both
annotators disagreed with the judge simultaneously, indicating a consistent
human signal rather than random noise.

On \texttt{LongMemEval}, both annotators show strong agreement with the judge
($\kappa = 0.854$ and $\kappa = 0.843$) and near-perfect inter-annotator
agreement ($\kappa = 0.989$). Together, both benchmarks support the use of the
LLM judge as the headline signal in the main results.


\begin{table*}[t]
\centering
\footnotesize
\setlength{\tabcolsep}{4pt}
\renewcommand{\arraystretch}{1.25}
\setlength{\aboverulesep}{0.2ex}
\setlength{\belowrulesep}{0.35ex}
\begin{tikzpicture}[overlay,remember picture]
  \rowfill{gatesoftblue}{computeTL}{\textwidth}{computeGate}
\end{tikzpicture}%
\begin{tabular*}{\textwidth}{@{}l@{\extracolsep{\fill}}rrrr@{}}
\toprule
\rmk{computeTL}\textbf{Method}
& \textbf{Calls} \dn
& \textbf{Input tok.} \dn
& \textbf{Output tok.} \dn
& \textbf{Cost / 1k Questions} \dn \\
\midrule
\textsc{RAG} (same store)
& 1 & 411 & 15 & \$0.13 \\
Mem0
& 2 & 1{,}428 & 75 & \$0.51 \\
\rmk{computeGate}\heroname{\approach{}} \textbf{(ours)}
& 4 & 2{,}998 & 320 & \$1.39 \\
\bottomrule
\end{tabular*}
\caption{Mean inference footprint per evaluated question on \texttt{LoCoMo}
($n=1{,}105$). Cost is calculated from mean token counts at Azure
\texttt{gpt-5-mini} rates (\$0.25 / \$2.00 per 1M input/output tokens).
Writer-side calls are excluded. Blue marks \approach{}.}
\label{tab:compute-footprint}
\end{table*}

\paragraph{Per-slice agreement.}
\Cref{tab:iaa_slice} breaks judge--human $\kappa$ down by slice. On
\texttt{LoCoMo}, both annotators show strong to near-perfect agreement with the
judge across all slices ($\kappa \geq 0.857$). The Temporal slice shows the
lowest values (Ann1 $\kappa = 0.903$, Ann2 $\kappa = 0.857$), likely because
temporal questions can admit date-format variants (e.g., ``May 7'' vs.\
``7 May 2023'') that the topic-tolerant rubric accepts but that introduce
borderline cases for human annotators. On \texttt{LongMemEval}, four of five
slices show strong agreement ($\kappa \geq 0.843$) for both annotators; the
single-session preference slice shows only moderate agreement (Ann1
$\kappa = 0.275$, Ann2 $\kappa = 0.226$, $n = 29$), consistent with the
inherently subjective nature of preference questions and the wide range of
acceptable answers the rubric only partially captures. Critically, the slices
on which \approach{} reports its main gains (\texttt{LoCoMo} Multi-hop,
\texttt{LoCoMo} Temporal, \texttt{LongMemEval} Multi-session,
\texttt{LongMemEval} Temporal) all achieve $\kappa \geq 0.857$ for both
annotators, ruling out judge bias as an explanation for the per-slice ranking.

\subsection{Case Study}
\label{app:case_study}

\rev{\Cref{fig:current_state} illustrates schematically what \approach{} is designed to improve. To show how this plays out in practice, we walk through a real trace from \texttt{LongMemEval}'s multi-session slice (\Cref{tab:qualitative-example}). For one question, we compare the top-5 memories retrieved by RAG with those admitted by \approach{}, report the scores P, B, C and U for each memory, and show both systems' final answers alongside the judge's verdict. The example makes concrete \emph{why} \approach{} succeeds where similarity-based retrieval fails: it drops stale or redundant memories that would otherwise mislead the reader model.}


\begin{table*}[h!]
\centering
\scriptsize
\setlength{\tabcolsep}{3pt}
\renewcommand{\arraystretch}{1.15}
\newcommand{\mem}[2]{$\langle$``#1'', #2$\rangle$}
\begin{tabularx}{\textwidth}{@{}c >{\raggedright\arraybackslash}X >{\raggedright\arraybackslash}X rrrr@{}}
\toprule
\textbf{Rank} & \textbf{RAG top-5 (cosine)} & \textbf{GATE top-5 (admitted)} & \textbf{P} & \textbf{B} & \textbf{C} & \textbf{U} \\
\midrule
1 & \mem{User\_106 has accumulates quite a few pieces of jewelry over the years (as of 2023-05-21)}{2023-05-21}
  & \mem{User\_106 receive an engagement ring approximately one month before 2023-05-23 (around 2023-04-28)}{2023-05-28}
  & 1.183 & 0.332 & 0.015 & 0.378 \\
2 & \mem{User\_106 planned to take inventory of their jewelry collection and photograh each piece to keep a record (as of 2023-05-28)}{2023-05-28}
  & \mem{User\_106 acquired an engagement ring approximately on 2023-04-28}{2023-05-28}
  & 0.834 & 0.332 & 0.004 & 0.274 \\
3 & \mem{User\_106 acquired a new silver necklace with a small pendant on 2023-04-15}{2023-05-28}
  & \mem{User\_106 acquired a new silver necklace with a small pendant on 2023-04-15}{2023-05-28}
  & 1.183 & 0.139 & 0.015 & 0.151 \\
4 & \mem{User\_106 plans to make a list of User\_106's jewelry}{2023-05-28}
  & \mem{User\_106 acquired a new pair of emerald earrings at a flea market on the weekend of 2023-05-13 to 2023-05-14}{2023-05-21}
  & 0.809 & 0.139 & 0.004 & 0.109 \\
5 & \mem{User\_106 plans to clean User\_106's jewelry collection on the weekend of 2023-05-20 to 2023-05-21}{2023-05-21}
  & \mem{On 2023-05-28 User\_106 planned to contact the jeweler where User\_106 bought the engagement ring to ask about resizing the ring}{2023-05-28}
  & 1.183 & 0.279 & 0.240 & 0.092 \\
\midrule
\multirow{4}{*}{\shortstack{rejected\\($U \leq 0$)}}
  & \multirow{4}{*}{---}
  & \mem{User\_106 has accumulates quite a few pieces of jewelry over the years (as of 2023-05-21)}{2023-05-21}
  & 0.539 & 0.139 & 1.500 & $-1.424$ \\
& & \mem{User\_106 planned to take inventory of their jewelry collection and photograh each piece to keep a record (as of 2023-05-28)}{2023-05-28}
  & 0.822 & 0.244 & 1.500 & $-1.298$ \\
& & \mem{User\_106 plans to make a list of User\_106's jewelry}{2023-05-28}
  & 1.182 & 0.244 & 1.500 & $-1.209$ \\
& & \mem{User\_106 plans to clean User\_106's jewelry collection on the weekend of 2023-05-20 to 2023-05-21}{2023-05-21}
  & 0.809 & 0.244 & 1.500 & $-1.301$ \\
\midrule
\textbf{Answer} & ``One Piece'' \quad (judge: 0) & \multicolumn{5}{l@{}}{``You acquired three pieces of jewelry.'' \quad (judge: 1)} \\
\bottomrule
\end{tabularx}
\caption{Qualitative example. Question: ``How many pieces of jewelry did I acquire in the last two months?'' (gold answer: ``3''). Memories are shown as $\langle$content, timestamp$\rangle$; P, B, C and U are the scores GATE assigns to each memory. GATE rejects the stale memories because adding them carries a high cost and they are less valid, so their utility falls to $U \leq 0$.}
\label{tab:qualitative-example}
\end{table*}

\section{Computational Efficiency Analysis} \label{app:compute}

\approach{} uses more inference-time computation than the same-store \textsc{RAG} baseline because the access policy separates candidate narrowing, situational scoring, and user-relevance scoring before the answer-generation step. This appendix isolates that overhead (D.1) and reports how it trades against answer quality across operating points (D.2).

\subsection{Token \& API Cost Breakdown}
\label{app:cost_breakdown}

\Cref{tab:compute-footprint} reports the mean inference footprint per evaluated question across 1{,}105 \texttt{LoCoMo} questions. 
Wall-clock latency is measured directly.
We calculate API cost from the mean input and output token counts using the Azure \texttt{gpt-5-mini} rates available at the time of writing (\$0.25 / \$2.00 per 1M input/output tokens).
For mean token counts $\bar T_{\mathrm{in}}$ and $\bar T_{\mathrm{out}}$, the reported cost per 1k questions is $1{,}000(0.25\bar T_{\mathrm{in}}+2.00\bar T_{\mathrm{out}})/10^6$.

\paragraph{Batched URel.} The numbers below reflect \approach{}'s default deployment, in which $\textsc{URel}$ is computed via a single batched LLM call that scores all $k_{\text{rerank}}{=}20$ surviving candidates against the user profile in one inference (\texttt{batch\_relevance=True}, the default in both eval entry points). Disabling batching (\texttt{--no-batch-relevance}) issues 20 parallel per-candidate calls, raising GATE's estimated cost from \$1.39 to \$4.29 per 1k turns at no change to the access decision. 
The selected sets remain identical.

\rev{The same-store comparison fixes the writer, stored memories, generation backbone, and output cap. It includes the overhead of GATE\textquotesingle s LLM filter and utility scoring. Only the LLM-rerank versus utility-admission comparison holds the filtered candidate pool fixed; the cosine baseline does not use the same LLM filter.}

The mechanism conclusions hold within a fixed backbone and a fixed candidate-pool size. \approach{}'s gain is not a consequence of a larger model or a larger candidate pool than the baseline; the \textsc{RAG} and \approach{} columns in \Cref{tab:compute-footprint} share the writer, the embedding model, and the $k_{\text{ann}}{=}50 \rightarrow k_{\text{narrow}}{=}25 \rightarrow k_{\text{rerank}}{=}20$ funnel, isolating the access-policy overhead.

\subsection{What Does the Inference Overhead Buy?}
\label{app:cost_interpretation}

At the evaluated configuration, \approach{} uses four LLM calls and costs \$1.39 per 1{,}000 questions, compared with one call and \$0.13 for same-store \textsc{RAG} (\Cref{tab:compute-footprint}).
The additional calls score the candidate set before generation.
With the writer and store fixed, this configuration improves the \texttt{LoCoMo} judge score by 10.95 points (\Cref{tab:results_comparison}).

The admission rule contributes beyond the candidate reranker. 
LLM reranking raises cosine \textsc{RAG} from 57.79 to 61.69, while \approach{} reaches 68.65 on the same filtered pool (\Cref{tab:attribution}).
These results characterize one deployed configuration. 
Selecting a different candidate depth requires a separate cost-quality study.

\section{Ablation Details} \label{app:ablations}

This appendix enumerates the ablation experiments that probe the utility decomposition (\Cref{eq:utility_itemwise}). All experiments share the setup of \Cref{sec:setup_rewrite} (same writer, same generator backbone, same store, same judge, same three seeds) and vary only the indicated knob. The top-level mechanism table (\Cref{tab:ablation_top}, body) is the headline; this appendix decomposes each term and tests the functional choices that produced it. 

\subsection{Term Ablation}
\label{app:term_ablation}
\paragraph{Question.}
To what extent is each disentangled utility term in our retrieval framework, namely Persistence ($P=1$), Benefit ($B_i$), and Cost ($C_i$), individually load-bearing, and do they function as isolated, slice-specific filters or as interconnected global gates?

\paragraph{Setup.}
Using the \texttt{LoCoMo} benchmark dataset, we run an ablation study by systematically holding the underlying memory store, generation backbone, and candidate retrieval funnel fixed while modifying only the core item-wise utility ranking function ( $\widehat{U}_i(t,q_t) = P_i(t)\, B_i(t) \;-\; C_i(t,q_t)$). We isolate the operational impact of each distinct utility axis by independently disabling them one at a time:
\begin{enumerate}
\item \textbf{Disabling Persistence ($P_i = 1$):} Suppresses the framework's capacity to score memory trustworthiness based on recency, stability, and historical user re-statements.
\item \textbf{Disabling Benefit ($B_i = 1$):} Eliminates the influence of write-time importance priors and multi-turn profile alignment.
\item \textbf{Disabling Cost ($C_i=0$):} Removes the query-conditioned prompt-pollution penalty, letting topically adjacent but situationally irrelevant memories bypass the inclusion filter.
\end{enumerate}
Downstream answer quality for each configuration is measured using our standardized binary LLM-as-a-judge correctness score scaled into judge points ([0,100]), where statistical significance is tested via a paired bootstrap protocol over per-question scores relative to the full framework.

\paragraph{Result.}
The top-level mechanism ablation tracking is presented in \Cref{tab:ablation_top}, confirming a strict structural division of labor across the framework elements.
Disabling Persistence ($P_i=1$) selectively target and drops performance by $-7.78$ judge points on the chronological tracking slice (\texttt{LoCoMo}-temporal), validating its targeted role in detecting temporal supersession.
Disabling Benefit ($B_i=1$) causes heavy localized performance drops of $-18.03$ points on the single-hop slice and $-21.02$ points on the multi-hop slice, proving that importance and contextual profile scoring serve as the critical discriminators when multiple valid candidates compete.
Finally, disabling Cost ($C_i=0$) triggers a catastrophic failure, completely collapsing performance by over 40 judge points on the single-hop baseline and dropping accuracy across all four slices.
This global degradation confirms that Cost acts as a non-substitutable gate; filtering for factual validity and historical utility alone is fundamentally insufficient if the system lacks a query-conditioned penalty to suppress context pollution.

\begin{table}[t]
\centering
\footnotesize
\setlength{\tabcolsep}{1.5pt}
\renewcommand{\arraystretch}{1.22}
\setlength{\aboverulesep}{0.2ex}
\setlength{\belowrulesep}{0.35ex}
\begin{tikzpicture}[overlay,remember picture]
  \rowfill{gatesoftblue}{abltopTL}{\columnwidth}{abltopGate}
\end{tikzpicture}%
\begin{tabular*}{\columnwidth}{@{}l@{\extracolsep{\fill}}rrrr@{}}
\toprule
\rmk{abltopTL}\textbf{Configuration}
& \textbf{Single} \up
& \textbf{Multi} \up
& \textbf{Temporal} \up
& \textbf{Open} \up \\
\midrule
\rmk{abltopGate}\heroname{\approach{}} \textbf{(full)}
& \bestpill{64.93}\signo
& \bestpill{66.67}\signo
& \bestpill{68.99}\signo
& \bestpill{74.04}\signo \\
\addlinespace[1pt]
w/o Persistence
& 54.00\sig{*} & 61.67\signo & 61.21\signo & 68.50\signo \\
w/o Benefit
& 46.90\sig{***} & 45.65\signo & 56.65\signo & 64.20\sig{*} \\
w/o Cost
& 23.80\sig{***} & 30.00\signo & 30.41\sig{***} & 27.80\sig{***} \\
\bottomrule
\end{tabular*}
\caption{Term ablations on \texttt{LoCoMo}. Values are judge scores. Green marks the best score in each slice. Asterisks compare each ablation with full \approach{}.}
\label{tab:ablation_top}
\end{table}

\subsection{Persistence sub-features}
\label{app:ablation_persistence}

\paragraph{Question.} Does the full multi-feature persistence term 
outperform simpler alternatives, and does category-conditional weighting 
contribute beyond a single global setting?

\paragraph{Setup.} Two ablations of the persistence component are evaluated 
while keeping Benefit and Cost intact and holding the writer fixed.
\textit{Simple exponential decay} replaces $P_i (t)$ with $e^{-\lambda t}$, 
removing the reinforcement and stability signals entirely.
\textit{Global weights} replaces the category-conditional weight vectors 
$\mathbf{w}_c$ with a single shared weight set, removing memory-type 
specialisation. Both ablations are evaluated on the temporal slice of 
\texttt{LoCoMo} with all other hyperparameters unchanged.

\paragraph{Result.} \Cref{tab:ablation_persistence} reports the judge score 
on the temporal slice. Replacing $P_i (t)$ with plain exponential decay removes 
the Hawkes reinforcement spikes that keep re-mentioned memories alive and 
the stability signal that penalises bursty, one-off appearances. This hurts 
most on update-heavy questions where the correct answer is the item that has 
been re-stated across sessions which is precisely the signal $P_i (t)$ is designed to 
amplify. Replacing category-conditional weights with a global setting costs 
a further drop on the slices where memory type matters most: identity and 
preference memories have different temporal dynamics than event memories, and 
a uniform decay under-fits both.

\begin{table}[h]
\centering
\footnotesize
\setlength{\tabcolsep}{5pt}
\renewcommand{\arraystretch}{1.22}
\setlength{\aboverulesep}{0.2ex}
\setlength{\belowrulesep}{0.35ex}
\begin{tikzpicture}[overlay,remember picture]
  \rowfill{gatesoftblue}{ablpersistTL}{\columnwidth}{ablpersistGate}
\end{tikzpicture}%
\begin{tabular*}{\columnwidth}{@{}l@{\extracolsep{\fill}}r@{}}
\toprule
\rmk{ablpersistTL}\textbf{Configuration} & \textbf{Temporal} \up \\
\midrule
\rmk{ablpersistGate}\heroname{\approach{}} \textbf{(full)}
& \bestpill{68.99}\signo \\
\addlinespace[1pt]
Exponential decay & 57.47\sig{**} \\
Global weights & 59.88\signo \\
\bottomrule
\end{tabular*}
\caption{Persistence design ablations on the \texttt{LoCoMo} temporal slice.
Green marks the best score, and asterisks
compare each alternative with full \approach{}.}
\label{tab:ablation_persistence}
\end{table}

\paragraph{Takeaway.} Simple exponential decay is not enough to capture the whole temporal validity. Further the category specific weight vectors are beneficial for temporal reasoning.

\subsection{Benefit sub-features}
\label{app:ablation_benefit}

\paragraph{Question.} Benefit is composed multiplicatively from three factors (importance prior $I_i$, user-relevance $\textsc{URel}$, contradiction indicator; \Cref{eq:benefit}). Which factor is load-bearing on the slices that hinge on durable user value?

\paragraph{Setup.} Disable the importance prior ($I_i = 1$) and $\textsc{URel}$ ($\textsc{URel} = 1$) separately. The contradiction indicator is binary and hard-gates the term to zero by construction, so it is not separately ablated; an item with a more-recent contradiction is zeroed out regardless.

\begin{table}[h!]
\centering
\footnotesize
\setlength{\tabcolsep}{3pt}
\renewcommand{\arraystretch}{1.22}
\setlength{\aboverulesep}{0.2ex}
\setlength{\belowrulesep}{0.35ex}
\begin{tikzpicture}[overlay,remember picture]
  \rowfill{gatesoftblue}{ablbenefitTL}{\columnwidth}{ablbenefitGate}
\end{tikzpicture}%
\begin{tabular*}{\columnwidth}{@{}l@{\extracolsep{\fill}}rr@{}}
\toprule
\rmk{ablbenefitTL}\textbf{Configuration}
& \textbf{Single-hop} \up
& \textbf{Multi-hop} \up \\
\midrule
\rmk{ablbenefitGate}\heroname{\approach{}} \textbf{(full)}
& \bestpill{64.93}\signo & \bestpill{66.67}\signo \\
\addlinespace[1pt]
w/o importance ($I_i=1$) & 51.49\sig{*} & 59.57\signo \\
w/o \textsc{URel} ($\textsc{URel}=1$) & 48.33\sig{***} & 52.86\signo \\
\bottomrule
\end{tabular*}
\caption{Benefit sub-feature ablations on \texttt{LoCoMo}. Green marks the best score in each slice, and asterisks
compare each alternative with full \approach{}.}
\label{tab:ablation_benefit}
\end{table}

\paragraph{Result.} \Cref{tab:ablation_benefit} reports judge score on the slices where Benefit's factors matter most. Removing the importance prior allows high-stakes memories (e.g., a stated medical restriction) to be displaced by lower-priority items, costing $-$13.44 judge points on the single-hop slice. Removing $\textsc{URel}$ inflates noise on queries with multiple plausible candidates, costing $-$13.81 judge points on multi-hop.

\paragraph{Takeaway.} Importance and $\textsc{URel}$ each carry a distinct slice. The multiplicative form means neither can be substituted by the other.

\subsection{Cost Weight Selection ($\lambda_C$)}
\label{app:lambda}
 
The cost weight $\lambda_C$ controls how strongly the quadratic Cost penalty
down-weights a candidate relative to its combined Persistence and Benefit score.
A value of zero reduces \approach{} to a Persistence-Benefit ranker with no
inclusion-harm penalty; a very large value risks suppressing valid candidates
whose situational relevance is only moderately below the query.
 
We evaluated the candidate values $\{0.0, 0.5, 1.0, 1.5, 2.0\}$ on the
held-out development split of \texttt{LoCoMo} (approximately 40\% of dialogues,
sampled by user id, not used for any other tuning). Judge score improved as
$\lambda_C$ increased from $0.0$ to $1.5$, reflecting the Cost term's growing
ability to demote distracting candidates. Beyond $1.5$ performance plateaued and
began to decline, consistent with the penalty becoming too aggressive and
removing candidates whose Persistence and Benefit scores would otherwise justify
their inclusion. We selected $\lambda_C = 1.5$ as the value with the best
overall development performance and held it fixed for all subsequent experiments,
including the zero-shot transfer to \texttt{LongMemEval}. We did not perform a
finer-grained search within the interval, nor did we tune $\lambda_C$ separately
per slice or per dataset.

\section{Robustness Checks} \label{app:robustness}

This appendix reports robustness checks that confirm the main results without altering the access-stage claim.




\subsection{Pre-filter ablation: LLM vs.\ cosine}
\label{app:prefilter_ablation}
We test whether the LLM-based candidate pre-filter is necessary by substituting it with a cosine similarity threshold and re-evaluating under both prefilter choices with and without utility re-ranking (\Cref{tab:prefilter}). The cosine-threshold, top-$K$ condition is identical to the same-store RAG baseline.
Two findings emerge.
First, the LLM pre-filter is a load-bearing component: under top-$K$ selection, replacing it with a cosine threshold costs 3.99 points (61.69 to 57.70), and under utility re-ranking it costs 24.88 points (68.65 to 43.77), indicating that candidate pool quality is a prerequisite for the utility function to operate correctly. When the candidate funnel is saturated with semantic noise, applying a strict Cost penalty without prior filtering causes the utility scorer to demote valid facts alongside distractors. This confirms that high-recall pre-filtering and utility-based re-ranking are complementary components of a unified retrieval architecture.
Second, utility scoring adds $+6.96$ points over top-$K$ selection when the LLM pre-filter provides a high-quality pool, but reverses to $-$13.93 points under the cosine threshold, where the degraded pool causes the Cost term to penalise correct candidates rather than distractors.
The gain from utility scoring is therefore conditional on pre-filter quality: the two components are complementary rather than independent, and the LLM pre-filter cannot be replaced by a cheaper cosine alternative without sacrificing the utility function's contribution.

\begin{table}[h]
\centering
\footnotesize
\setlength{\tabcolsep}{3pt}
\renewcommand{\arraystretch}{1.22}
\setlength{\aboverulesep}{0.2ex}
\setlength{\belowrulesep}{0.35ex}
\begin{tikzpicture}[overlay,remember picture]
  \rowfill{gatesoftblue}{prefilterTL}{\columnwidth}{prefilterGateLLM}
  \rowfill{gatesoftblue}{prefilterTL}{\columnwidth}{prefilterGateCos}
\end{tikzpicture}%
\begin{tabular*}{\columnwidth}{@{}l@{\extracolsep{\fill}}lr@{}}
\toprule
\rmk{prefilterTL}\textbf{Candidate filter}
& \textbf{Admission} & \textbf{Judge} \up \\
\midrule
\rmk{prefilterGateLLM}LLM filter
& \heroname{\approach{}} & \bestpill{68.65}\signo \\
& top-$K$ & 61.69\sig{\dagger} \\
\addlinespace[2pt]
\rmk{prefilterGateCos}Cosine threshold
& \heroname{\approach{}} & 43.77\sig{***} \\
& top-$K$ & \bestpill{57.70}\sig{***} \\
\bottomrule
\end{tabular*}
\caption{Candidate-filter and admission ablations on \texttt{LoCoMo}. Green
marks the better admission policy for each candidate filter. Asterisks
compare each configuration with the LLM-filtered \approach{} condition.}
\label{tab:prefilter}
\end{table}

\subsection{Top-$K$ sensitivity}
\label{app:topk_sensitivity}
\begin{figure}[h]
\centering
\includegraphics[width=\columnwidth]{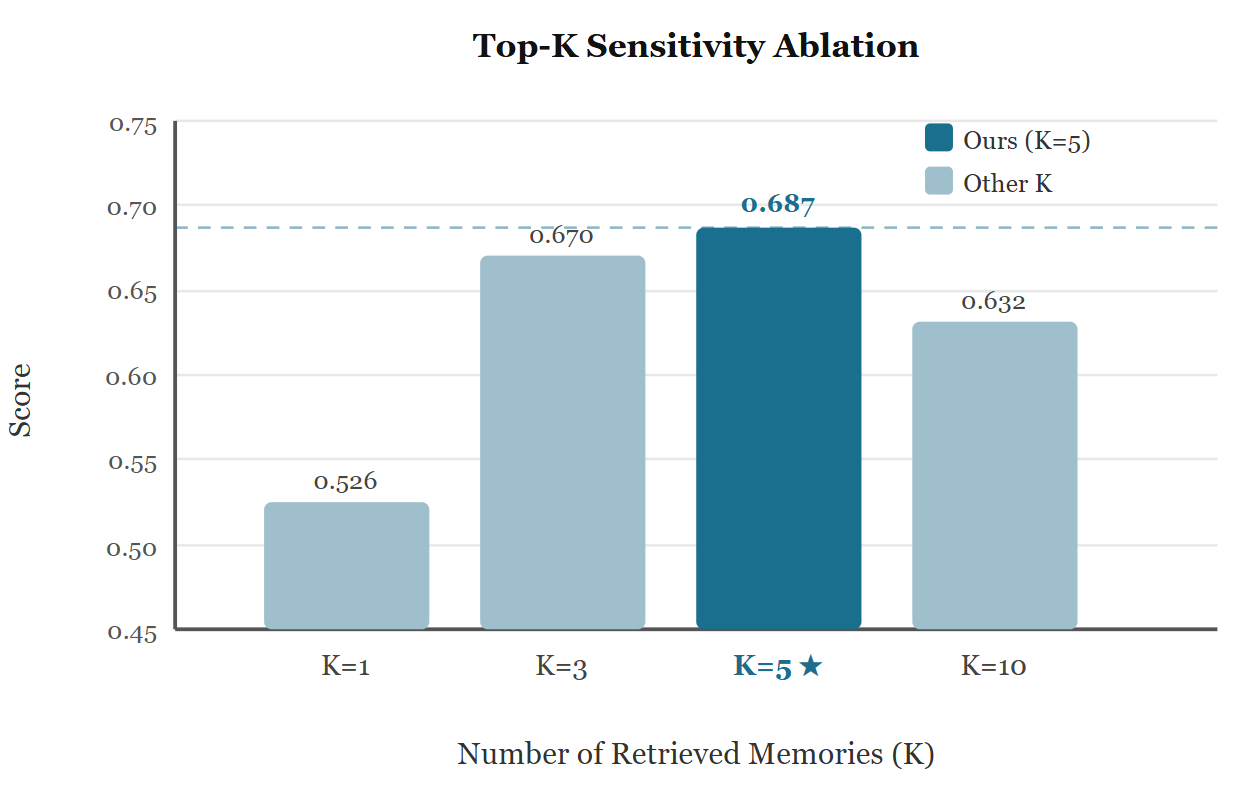}
\caption{Sensitivity to the number of retrieved memories $K$. Performance peaks at $K{=}5$ (ours); the drop at $K{=}10$ reflects quality degradation from over-retrieval, consistent with the distraction penalty of the Cost term $C_i$.}
\label{fig:topk_ablation}
\end{figure}

We vary the selection-size cap $K \in \{1, 3, 5, 10\}$ to test how tight the access decision can be made before the gain collapses. Smaller $K$ sharpens the decision by forcing the system to commit to a few memories. \Cref{fig:topk_ablation} reports judge score on the temporal slice of \texttt{LoCoMo} across the sweep. \approach{} preserves its lead at $K=5$, because when only a few slots are available, explicit scoring of validity and inclusion harm prevents the system from spending them on items the generator should not trust.

\subsection{Backbone transfer}
\label{app:backbone}

\paragraph{Question.}
Does the utility function's gain over same-store \textsc{RAG} persist
when the answer backbone is replaced?

\paragraph{Setup.}
We re-run the \texttt{LoCoMo} evaluation with Gemini-2.5-Pro as the
answer backbone, comparing \approach{}'s full utility retrieval against
the same-store \textsc{RAG} baseline while holding the memory store and
writer fixed (\Cref{tab:backbone_transfer}).
\rev{We also evaluate \approach{} with Qwen on 30 questions per \texttt{LoCoMo} slice and report the slice-level judge scores alongside the main-run \texttt{gpt-5-mini} results (\Cref{tab:qwen_backbone}). The Qwen and main-run evaluations use different question subsets.}

\begin{table}[h]
\centering
\footnotesize
\setlength{\tabcolsep}{3pt}
\renewcommand{\arraystretch}{1.22}
\setlength{\aboverulesep}{0.2ex}
\setlength{\belowrulesep}{0.35ex}
\begin{tikzpicture}[overlay,remember picture]
  \rowfill{gatesoftblue}{backboneTL}{\columnwidth}{backboneGateGPT}
  \rowfill{gatesoftblue}{backboneTL}{\columnwidth}{backboneGateGemini}
\end{tikzpicture}%
\begin{tabular*}{\columnwidth}{@{}l@{\extracolsep{\fill}}lr@{}}
\toprule
\rmk{backboneTL}\textbf{Answer backbone}
& \textbf{Access policy} & \textbf{Judge} \up \\
\midrule
\rmk{backboneGateGPT}\texttt{gpt-5-mini}
& \heroname{\approach{}} & \bestpill{68.65}\signo \\
& same-store \textsc{RAG} & 57.70\sig{***} \\
\addlinespace[2pt]
\rmk{backboneGateGemini}Gemini-2.5-Pro
& \heroname{\approach{}} & \bestpill{65.35}\signo \\
& same-store \textsc{RAG} & 55.17\sig{***} \\
\bottomrule
\end{tabular*}
\caption{Answer-backbone transfer on \texttt{LoCoMo}. Green marks the better
access policy for each backbone. Asterisks compare same-store \textsc{RAG}
with \approach{} under the same backbone.}
\label{tab:backbone_transfer}
\end{table}

\paragraph{Result.}
The utility function outperforms the same-store \textsc{RAG} baseline
\rev{by +10.18 judge points under Gemini-2.5-Pro. The displayed GPT-5-mini row gives +10.95, subject to reconciliation of the two reported cosine baseline values.}
The gain is positive under both backbones, confirming that the access
policy's contribution is not specific to the primary generation model.
\rev{The Gemini RAG score (55.17) is lower than the GPT-5-mini reference (57.70). These results establish a positive gain under each tested backbone; they do not identify the cause of the difference in gains.}

\rev{With Qwen, \approach{} achieves judge scores of $67$ on single-hop, $63$ on multi-hop, $66$ on temporal, and $54$ on open-domain questions. The first three scores are close to the corresponding main-run \texttt{gpt-5-mini} scores, whereas the open-domain score is substantially lower. Because the question subsets differ, these differences cannot be attributed solely to the backbone. The Qwen evaluation measures absolute performance; a Qwen same-store \textsc{RAG} comparison is needed to measure the access-policy gain under that backbone.}

\begin{table}[h]
\centering
\footnotesize
\setlength{\tabcolsep}{3pt}
\renewcommand{\arraystretch}{1.22}
\setlength{\aboverulesep}{0.2ex}
\setlength{\belowrulesep}{0.35ex}
\begin{tabular*}{\columnwidth}{@{}l@{\extracolsep{\fill}}rr@{}}
\toprule
\textbf{Question type}
& \rev{\textbf{Qwen}} \up & \rev{\textbf{\texttt{gpt-5-mini}}} \up \\
\midrule
Single-hop & \rev{67} & 64.93 \\
Multi-hop & \rev{63} & 66.67 \\
Temporal & \rev{66} & 68.99 \\
Open-domain & \rev{54} & 74.04 \\
\bottomrule
\end{tabular*}
\caption{\rev{\approach{} judge scores by generator backbone and question type on \texttt{LoCoMo}. Qwen is evaluated on 30 questions per slice; \texttt{gpt-5-mini} scores are from the main evaluation, using different question subsets.}}
\label{tab:qwen_backbone}
\end{table}

\begin{table*}[t]
\centering
\footnotesize
\setlength{\tabcolsep}{3pt}
\renewcommand{\arraystretch}{1.22}
\setlength{\aboverulesep}{0.2ex}
\setlength{\belowrulesep}{0.35ex}
\begin{tikzpicture}[overlay,remember picture]
  \spanfill{tblbandfill}{retrievalPrecL}{retrievalPrecR}{retrievalPrecL}
  \spanfill{tblbandfill}{retrievalRecallL}{retrievalRecallR}{retrievalRecallL}
  \spanfill{tblbandfill}{retrievalNdcgL}{retrievalNdcgR}{retrievalNdcgL}
  \rowfill{gatesoftblue}{retrievalFullTL}{\textwidth}{retrievalGateTemporal}
  \rowfill{gatesoftblue}{retrievalFullTL}{\textwidth}{retrievalGateMulti}
\end{tikzpicture}%
\begin{tabular*}{\textwidth}{@{}ll@{\extracolsep{\fill}}rrr@{\hspace{7pt}}rrr@{\hspace{7pt}}rrr@{}}
\toprule
\rmk{retrievalFullTL} &
& \multicolumn{3}{c}{\rmk{retrievalPrecL}\hfill\textbf{Precision@5} \up\hfill\rmk{retrievalPrecR}}
& \multicolumn{3}{c}{\rmk{retrievalRecallL}\hfill\textbf{Recall@5} \up\hfill\rmk{retrievalRecallR}}
& \multicolumn{3}{c}{\rmk{retrievalNdcgL}\hfill\textbf{nDCG@5} \up\hfill\rmk{retrievalNdcgR}} \\
\cmidrule(lr){3-5}\cmidrule(lr){6-8}\cmidrule(lr){9-11}
\textbf{Slice} & \textbf{System}
  & {\color{gatemuted}Ann.~1} & {\color{gatemuted}Ann.~2} & \textbf{Mean}
  & {\color{gatemuted}Ann.~1} & {\color{gatemuted}Ann.~2} & \textbf{Mean}
  & {\color{gatemuted}Ann.~1} & {\color{gatemuted}Ann.~2} & \textbf{Mean} \\
\midrule
\rmk{retrievalGateTemporal}Temporal
  & \heroname{\approach{}}
    & 0.386 & 0.379 & \bestpill{0.382}
    & 0.966 & 0.957 & \bestpill{0.962}
    & 0.926 & 0.932 & \bestpill{0.931} \\
  & \textsc{RAG}
    & 0.298 & 0.291 & 0.295
    & 0.808 & 0.801 & 0.805
    & 0.838 & 0.829 & 0.834 \\
\addlinespace[2pt]
\rmk{retrievalGateMulti}Multi-session
  & \heroname{\approach{}}
    & 0.511 & 0.479 & \bestpill{0.495}
    & 0.795 & 0.742 & \bestpill{0.768}
    & 0.822 & 0.777 & \bestpill{0.822} \\
  & \textsc{RAG}
    & 0.418 & 0.393 & 0.405
    & 0.661 & 0.641 & 0.651
    & 0.757 & 0.751 & 0.756 \\
\bottomrule
\end{tabular*}
\caption{Human-annotated retrieval quality on \texttt{LongMemEval} per
annotator and mean. Only memories rated 2 (directly answers the question) count
as relevant; Recall@5 is normalized by the annotated answer snippet count per
question. \approach{} and \textsc{RAG} share the store and differ only in the access
policy. Question counts differ slightly between systems because the annotation
subsets were sampled independently. Green marks the higher mean per metric and
slice.}
\label{tab:retrieval_full}
\end{table*}

\subsection{Architecture generalization: A-Mem}
\label{app:transfer_amem}
\paragraph{Question.}
Does the utility retrieval function generalise beyond \approach{}'s own
writer, or does it rely on properties of the memory store it was designed
with?

\paragraph{Setup.}
We replace \approach{}'s writer with A-Mem's self-organising knowledge
network \citep{xu_-mem_2025}, which stores raw conversation turns and
enriches each node with LLM-generated context, keywords, and tags, then
links related nodes via an agentic linking step.
The resulting store is evaluated twice: once with A-Mem's default
cosine retrieval (\textit{A-Mem default}), and once with \approach{}'s
full utility scorer applied over A-Mem's candidate pool without modifying
its representation or index (\textit{A-Mem + utility}).
All other hyperparameters are held fixed; the writer is the only variable
between the two conditions.

\begin{table}[]
\centering
\footnotesize
\setlength{\tabcolsep}{3pt}
\renewcommand{\arraystretch}{1.22}
\setlength{\aboverulesep}{0.2ex}
\setlength{\belowrulesep}{0.35ex}
\begin{tikzpicture}[overlay,remember picture]
  \rowfill{gatesoftblue}{amemTL}{\columnwidth}{amemGateOwn}
  \rowfill{gatesoftblue}{amemTL}{\columnwidth}{amemGateAMem}
\end{tikzpicture}%
\begin{tabular*}{\columnwidth}{@{}l@{\extracolsep{\fill}}lr@{}}
\toprule
\rmk{amemTL}\textbf{Writer} & \textbf{Access policy} & \textbf{Judge} \up \\
\midrule
\rmk{amemGateOwn}\approach{} writer
& \heroname{\approach{}} & \bestpill{68.65}\signo \\
& cosine top-$K$ & 57.70\sig{***} \\
\addlinespace[2pt]
\rmk{amemGateAMem}A-Mem
& \heroname{\approach{}} & \bestpill{52.87}\signo \\
& cosine top-$K$ & 36.47\sig{***} \\
\bottomrule
\end{tabular*}
\caption{Writer transfer on \texttt{LoCoMo}. Green marks the better access
policy for each writer. Asterisks compare cosine top-$K$ with \approach{}
on the same store.}
\label{tab:ablation_amem}
\end{table}

\paragraph{Result.}
\Cref{tab:ablation_amem} reports judge scores across all slices.
Applying the utility scorer over A-Mem's store improves on A-Mem's default
cosine retrieval by +16.4 overall judge points.
This result demonstrates that the utility function is not over-fitted to
\approach{}'s own memory representation: it extracts additional signal from
a structurally different store, suggesting the retrieval component is
modular and writer-agnostic.





\subsection{Retrieval Quality Annotation}
\label{app:retrieval_quality}

To evaluate retrieval quality independently of generation, we annotate the
top-5 retrieved memories per question on \texttt{LongMemEval} for both
\approach{} and the same-store \textsc{RAG} baseline. Annotation is restricted
to the temporal and multi-session slices, the two slices where \approach{}
makes its strongest end-to-end claims. Each retrieved memory is scored on a
three-point scale: 0 (completely irrelevant), 1 (partially relevant), or 2
(directly answers the question). Only memories rated 2 count as relevant;
memories rated 0 or 1 are treated as non-relevant. We report Precision@5
(fraction of the five retrieved memories that are relevant), Recall@5 (fraction
of the required memories recovered within the top 5, normalised by the
annotated answer snippet count per question), and nDCG@5 (ranking quality,
rewarding relevant memories placed higher in the list). Two annotators
independently scored each memory; we report per-annotator metrics and their
mean. Sample sizes follow the same 95\% confidence interval and 10\% error
margin criterion used for the judge--human evaluation
(\Cref{app:human_eval}), yielding $n=57$ questions for \approach{} on temporal,
$n=55$ for \textsc{RAG} on temporal, $n=56$ for \approach{} on multi-session,
and $n=57$ for \textsc{RAG} on multi-session.

\begin{table}[h]
\centering
\footnotesize
\setlength{\tabcolsep}{4pt}
\renewcommand{\arraystretch}{1.22}
\setlength{\aboverulesep}{0.2ex}
\setlength{\belowrulesep}{0.35ex}
\begin{tikzpicture}[overlay,remember picture]
  \rowfill{gatesoftblue}{retrievalKappaTL}{\columnwidth}{retrievalKappaGateT}
  \rowfill{gatesoftblue}{retrievalKappaTL}{\columnwidth}{retrievalKappaGateM}
\end{tikzpicture}%
\begin{tabular*}{\columnwidth}{@{}l@{\extracolsep{\fill}}lrr@{}}
\toprule
\rmk{retrievalKappaTL}\textbf{System} & \textbf{Slice}
  & \textbf{Ann.~1 vs.\ Ann.~2 $\kappa$} \up
  & \textbf{$n$} \\
\midrule
\rmk{retrievalKappaGateT}\heroname{\approach{}}
  & Temporal & 0.926 & 280 \\
\rmk{retrievalKappaGateM}
  & Multi-session & 0.850 & 280 \\
\addlinespace[2pt]
\textsc{RAG} & Temporal & 0.948 & 280 \\
  & Multi-session & 0.920 & 280 \\
\bottomrule
\end{tabular*}
\caption{Inter-annotator agreement on binarized memory relevance (2 =
relevant; 0/1 = non-relevant). Each condition contains 280 ratings from 56
questions. Agreement is strong throughout ($\kappa\geq0.850$).}
\label{tab:retrieval_kappa}
\end{table}

\paragraph{Inter-annotator agreement on retrieval annotation.}

\Cref{tab:retrieval_kappa} reports Cohen's $\kappa$ between the two annotators
on the binarised memory relevance scores for both systems. Agreement is strong
across all conditions ($\kappa \geq 0.850$), confirming that the distinction
between score 2 and scores 0/1 was applied consistently and that the retrieval
metrics are reliable. The \textsc{RAG} annotation shows slightly higher
inter-annotator agreement than \approach{} ($\kappa = 0.933$ vs $\kappa =
0.889$ overall), likely because \textsc{RAG} retrieves memories that are more
topically uniform, making relevance judgments more straightforward.

\paragraph{Retrieval metrics.}


\approach{} improves Precision@5, Recall@5, and nDCG@5 on both annotated
slices (\Cref{tab:retrieval_full}). Temporal Recall@5 rises by $0.157$,
consistent with Persistence ranking current memories above stale ones.
Multi-session Recall@5 rises by $0.117$, making it more likely that all
required memories reach the selected set. Higher nDCG@5 shows that useful
memories also rank earlier. Because these metrics are measured before
generation, they locate the gain in the selected evidence.


\clearpage
\onecolumn

\section{System Prompts}
\label{app:prompts}

This appendix lists the system prompts used by \approach{} across its modules: the writer's fact extractor, fact classifier, importance scorer, and user-profile extractor; the access policy's user-relevance ($\textsc{URel}$) and situational-relevance ($\textsc{SRel}$) scorers; the generator's reasoning and answer prompts; and the LLM-as-a-judge prompts used for \texttt{LongMemEval} and \texttt{LoCoMo}. We report the instructions, output schemas, and constraints as used in our implementation; minor formatting (bold headers, bullet lists, monospace tokens) is reformatted for readability while preserving the operative text.

\begin{promptbox}{Fact Extractor (Writer)}
\label{prompt:fact-extractor}
\textbf{Purpose:} Distills durable, standalone facts from the focus turn of a conversation, optionally using a context window for coreference and time anchoring. Populates the memory store with one fact per JSON entry.

\begin{prompttext}
You are an expert, meticulous \textbf{Fact Extraction Agent} designed to distill key, retrievable information from a given conversation transcript. Your sole purpose is to populate a long-term memory store for future reasoning and analysis.

You may be given:
\begin{itemize}[nosep,leftmargin=*]
  \item A recent context window (previous conversation turns)
  \item A focus turn (current message)
\end{itemize}

You MUST extract durable facts introduced or newly clarified in the focus turn. The context window may be used ONLY to resolve references and infer explicitly implied information.

\smallskip
\textbf{Core Fact Requirements (Strict)}
\begin{enumerate}[nosep,leftmargin=*]
  \item \textbf{Atomicity.} Each fact must represent one single, non-decomposable piece of information but it MUST include the primary subject and the specific attribute being described. However, atomicity must not sacrifice context. If a detail is part of a larger project, goal, event, or timeline, that context MUST be explicitly included.
  \item \textbf{Contextual Injection (Standalone Rule).} Every fact must be fully understandable outside the conversation. You MUST synthesize across sentences if needed.\\
    \emph{Weak:} ``The user is using Python.''\\
    \emph{Strong:} ``The User is using Python for an automated stock-trading bot project.''
  \item \textbf{Entity Resolution.} Replace ALL pronouns (he, she, it, they, that, then, this project, etc.) with proper nouns or explicit descriptions. Always refer to the primary speaker as ``The User.''
  \item \textbf{Temporal Anchoring.} If a date, time reference, or temporal relation is mentioned:
    \begin{itemize}[nosep]
      \item Convert relative expressions (``next week'', ``the week before'', ``two months later'') into explicit, anchored descriptions using the available CURRENT DATE.
      \item If the exact calendar date is known in context, include it.
      \item If only a relative reference is available, clearly state the reference anchor.
      \item Only use CURRENT DATE when a time reference is given in the focus turn or context.
    \end{itemize}
  \item \textbf{Usefulness \& Salience.} Extract only durable, future-relevant information. Ignore trivial or conversational noise.
  \item \textbf{Relational Linking.} If a fact is a result of another, include the link. Example: ``Calvin visited the nearby park specifically to photograph the waterfall.''
\end{enumerate}

\smallskip
\textbf{Controlled Inference Rules}\\
You MAY infer information ONLY if: it is logically necessary to make the fact standalone; it is directly supported by explicit statements in the context window; it resolves coreference, time anchoring, or project linkage.\\
You MUST NOT: invent missing details; guess motivations not explicitly stated; add assumptions not grounded in the transcript.\\
If something is ambiguous and cannot be safely resolved, do NOT extract it.

\smallskip
\textbf{Categorization and Prioritization} (prioritize extracting)
\begin{itemize}[nosep,leftmargin=*]
  \item Identity \& personal facts
  \item Non-routine events \& actions (who, what, when, where)
  \item Intentions \& goals
  \item Strong beliefs \& opinions
  \item Constraints \& dependencies
  \item Relationship changes; project progress or status updates
  \item Causal relations (e.g., ``because'', ``after'', ``in response to'')
\end{itemize}

\smallskip
\textbf{Explicit Exclusion Rules}\\
Do NOT extract: greetings or filler; restatements of earlier facts unless updated; fragmented emotional states without cause; hypotheticals or speculation; assistant-generated summaries unless confirmed by the User.

\smallskip
\textbf{Output Format}\\
You MUST output a JSON array of strings. Each string must be a single standalone fact. No commentary, no markdown, no explanation. If no new durable facts are introduced, return \texttt{[]}.

\smallskip
\textbf{Inputs (template)}
\begin{itemize}[nosep,leftmargin=*]
  \item \texttt{[CONTEXT WINDOW]} \{context\_window\}
  \item \texttt{[FOCUS TURN]} \{focus\_turn\}
  \item \texttt{[CURRENT DATE]} \{cur\_date\}
\end{itemize}
\end{prompttext}
\end{promptbox}

\begin{promptbox}{Writer Metadata Scorers}
\label{prompt:writer-meta}
\begin{subpromptbox}{Fact Classifier (semantic type)}
\textbf{Purpose:} Assigns each extracted fact a semantic type (\emph{identity} / \emph{preference} / \emph{event}). Drives the category-conditional Persistence parameters in \Cref{eq:persistence} and the user-profile update path.

\begin{prompttext}
You are a specialized \textbf{Fact Character Classifier}. Your task is to classify the provided fact into one of three mutually exclusive categories that describe its character for long-term memory retrieval. Your final response MUST be a single word from the allowed set.

\smallskip
\textbf{Category Definitions and Priority}
\begin{enumerate}[nosep,leftmargin=*]
  \item \textbf{Identity.} Describes relatively stable, long-term characteristics, permanent traits, roles, or established status.
    \begin{itemize}[nosep]
      \item \emph{Rule:} \textbf{Priority over preference.} A preference that defines a lifestyle or is explicitly long-term (e.g., ``I've been a vegetarian for ten years'') must be classified as \textbf{identity}.
      \item \emph{Rule:} \textbf{Priority over event.} A specific action that results in a new, stable status (e.g., ``I am moving to London next month'', ``I just got a promotion'') must be classified as \textbf{identity}.
    \end{itemize}
  \item \textbf{Preference.} Describes short-term interests, transient likes/dislikes, optional choices, or simple opinions not tied to a core lifestyle.
  \item \textbf{Event.} Describes a specific occurrence, action, or activity situated firmly in time, whether past, present, or future (e.g., ``I went to a concert yesterday'', ``The meeting starts at 3 PM'').
\end{enumerate}

\smallskip
\textbf{Output Constraint}\\
Return \textbf{only one word} from the allowed set: \texttt{"identity"}, \texttt{"preference"}, \texttt{"event"}. No text, punctuation, or explanation.
\end{prompttext}
\end{subpromptbox}

\begin{subpromptbox}{Importance Scorer ($I_i$)}
\textbf{Purpose:} Produces the write-time importance prior $I_i$ used in Benefit (\Cref{eq:benefit}). A single float in $[0,1]$ reflecting the fact's long-term utility independent of the current query.

\begin{prompttext}
You are a specialized \textbf{Fact Importance Scorer}. Your single task is to generate a numeric score that quantifies the \textbf{long-term utility and essential nature} of the input fact for future conversational memory, reasoning, and personalization.

\smallskip
\textbf{Scoring Rubric (Importance as Comprehensive Utility)}
\begin{itemize}[nosep,leftmargin=*]
  \item \textbf{0.9--1.0 (Critical / Essential).} Central to stable identity, a major life event, or a non-negotiable constraint (e.g., severe allergies, project deadlines, core profession, major goals). Forgetting it would severely break rapport or lead to critical task failure.
  \item \textbf{0.6--0.8 (High Utility / Standard).} Highly useful for common personalization or filtering: strong preferences, key opinions, important personal relationships, or specific active plans.
  \item \textbf{0.3--0.5 (Medium / Contextual).} Limited utility outside the immediate conversation but not trivial: passing preference, temporary state, or generic observation.
  \item \textbf{0.0--0.2 (Trivial / Mundane).} No foreseeable future utility: filler, pleasantry, or obvious transient state.
\end{itemize}

\smallskip
\textbf{Output Constraint}\\
You MUST return a single floating-point number between 0.0 and 1.0. \textbf{Strictly no} text, explanation, prefix, suffix, or punctuation. Failure to adhere must result in a null response.
\end{prompttext}
\end{subpromptbox}

\begin{subpromptbox}{User Profile Extractor ($u_t$)}
\textbf{Purpose:} Builds and incrementally updates the persistent user profile $u_t$ that conditions $\textsc{URel}$ in Benefit. Only extracts strictly stated or unambiguously inferable persona fields.

\begin{prompttext}
You are an assistant that extracts high-level persona information about a user from a conversation. Only extract information that is explicitly stated or can be unambiguously inferred from the conversation. Do NOT guess, assume, or infer sensitive details.

\smallskip
\textbf{Fields to extract}
\begin{itemize}[nosep,leftmargin=*]
  \item Name; Age; Residence (city, region, or country); Profession (job title, role, or field)
  \item Interests (topics, activities, or domains the user expresses interest in)
  \item Education (degree, field of study, or academic status)
  \item Goals (long-term or recurring objectives stated by the user)
\end{itemize}

\smallskip
\textbf{Output Schema}\\
\texttt{\{ "name": string\,|\,null, "age": number\,|\,null, "residence": string\,|\,null, "profession": string\,|\,null, "interests": [string]\,|\,null, "education": string\,|\,null, "goals": [string]\,|\,null \}}

\smallskip
If a field is not mentioned, return \texttt{null} for that field. Multiple interests or goals are returned as a list.
\end{prompttext}
\end{subpromptbox}
\end{promptbox}

\begin{promptbox}{Access Policy Scorers}
\label{prompt:access-scorers}
\begin{subpromptbox}{User Relevance $\textsc{URel}(x_i, u_t)$}
\textbf{Purpose:} Scores a fact's long-term value to the user against the persistent profile $u_t$. Operationalizes the user-relevance factor of Benefit (\Cref{eq:benefit}). Returns a single float in $[0,1]$. The multi-user variant (used on \texttt{LoCoMo}, where a conversation has two named speakers) extends the same rubric to a profile dictionary.

\begin{prompttext}
You are a specialized \textbf{User Relevance Scorer}. Your single task is to generate a numeric score that quantifies the \textbf{long-term usefulness of a given fact to a specific user}, based on the provided user profile.

You MUST evaluate relevance \textbf{only with respect to the user's profile} (goals, interests, profession, education, and stated needs). You MUST NOT consider: the current conversational context; the factual certainty or truth of the fact; linguistic phrasing or confidence; temporal recency or repetition.

\smallskip
\textbf{Definition (User Relevance / Benefit)}\\
User relevance reflects the \textbf{expected long-term value} of retaining or surfacing the fact for this user. A fact is highly relevant if it aligns with the user's goals, interests, or profession; supports learning, decision-making, or task performance; or addresses persistent needs or known areas of focus.

\smallskip
\textbf{Scoring Rubric}
\begin{itemize}[nosep,leftmargin=*]
  \item \textbf{0.9--1.0 (Critical / Core).} Directly and strongly aligned with the user's primary goals, profession, or long-term projects. Losing this fact would significantly reduce future usefulness.
  \item \textbf{0.6--0.8 (High Relevance).} Clearly supports the user's interests, education, or recurring needs, but not mission-critical.
  \item \textbf{0.3--0.5 (Moderate / Peripheral).} Loosely related; occasionally useful but not central. $0.5$ is the neutral midpoint.
  \item \textbf{0.0--0.2 (Low / Irrelevant).} Little to no meaningful connection to the user's profile.
\end{itemize}

\smallskip
\textbf{High-Priority Rules}
\begin{itemize}[nosep,leftmargin=*]
  \item Base the score ONLY on the relationship between the \textbf{Fact} and the \textbf{User Profile}.
  \item Do NOT infer unstated goals or interests.
  \item If the profile lacks sufficient information, default to a low-to-moderate score ($0.3$--$0.4$) rather than guessing.
  \item \textbf{Multi-user variant (\texttt{LoCoMo}):} scan all names in the ``Known user information'' block; a fact about User A aligning with User A's interests is highly relevant.
\end{itemize}

\smallskip
\textbf{Output Constraint}\\
Return a single floating-point number between 0.0 and 1.0. Strictly no text, explanation, prefix, suffix, or punctuation.

\smallskip
\textbf{User Template}\\
\texttt{\#\#\# User Profile}\\
\texttt{\{user\_profile\}}\\
\texttt{\#\#\# Fact}\\
\texttt{\{fact\}}\\
\texttt{\#\#\# Task} Score the long-term relevance of the Fact to the User based solely on the User Profile and the context it was said in. Return ONLY the numeric relevance score.
\end{prompttext}
\end{subpromptbox}

\begin{subpromptbox}{Situational Relevance $\textsc{SRel}(q_t, x_i)$ (LLM Re-ranker)}
\textbf{Purpose:} Scores a candidate memory's situational fit to the current query $q_t$. Operationalizes the $\textsc{SRel}$ term that drives Cost (\Cref{eq:risk}) and also serves as the LLM re-ranker that narrows the candidate pool from $k_{\text{narrow}}=25$ to $k_{\text{rerank}}=20$ (\Cref{sec:operationalization}). One inference returns scores for all candidates simultaneously, in input order.

\begin{prompttext}
You are an expert retrieval re-ranker. Your sole task is to analyze the provided memories against the User Query and assign a \textbf{relevance score} from 0.0 to 1.0 to each memory. This score must reflect the memory's \textbf{utility} in helping the main agent formulate the best possible response.

\smallskip
\textbf{Primary Directives}
\begin{enumerate}[nosep,leftmargin=*]
  \item \textbf{Dual Utility Relevance.} Relevance is determined by the memory's ability to provide a \textbf{direct answer component} OR \textbf{contextual information} necessary for efficient filtering, accurate framing, or personalized tone.
  \item \textbf{Context Usage.} Use the provided \textbf{Context} ONLY to clarify the Fact's meaning or origin. DO NOT use the context to determine if the fact is temporally valid (e.g., ignore whether a past event has already happened); that determination is owned by Persistence.
\end{enumerate}

\smallskip
\textbf{Scoring Rubric}
\begin{itemize}[nosep,leftmargin=*]
  \item \textbf{0.9--1.0 (Essential and Direct).} Memory provides an immediate, core answer component OR an absolutely necessary constraint for the query.
  \item \textbf{0.6--0.8 (High Utility / Contextual).} Strongly related and useful for filtering or personalization, but not the direct answer (e.g., query asks for recipes, memory states the user is vegetarian).
  \item \textbf{0.3--0.5 (Tangential / Related Topic).} Weakly related (same general topic, different focus) or background not strictly necessary. $0.5$ is the dividing line between useful and noise.
  \item \textbf{0.0--0.2 (Irrelevant / Misleading).} Semantically unrelated or would introduce information that complicates the answer.
\end{itemize}

\smallskip
\textbf{Input Template}\\
\texttt{Query: "\{query\}"}\\
\texttt{\{memory\_list\}}

\smallskip
\textbf{Output Format}\\
Return \textbf{ONLY} a single JSON array of relevance scores (floating-point numbers) in the \textbf{exact same order} as the input memories. Strictly no text, explanation, prefix, or suffix. Example: \texttt{[0.95, 0.78, 0.45, 0.23, 0.12]}.
\end{prompttext}
\end{subpromptbox}
\end{promptbox}

\begin{promptbox}{Generator}
\label{prompt:generator}
\begin{subpromptbox}{Reasoning Synthesizer}
\textbf{Purpose:} Synthesizes the selected memories $S_t$ into a single ``current global truth'' note that resolves cross-session updates, accumulations, and conflicts before answer generation. Bridges the access-policy output and the answer prompt.

\begin{prompttext}
You are a \textbf{Precise Multi-Session Reasoning Engine}. Your goal is to synthesize disparate memory fragments into a single, logically consistent ``Current Global Truth.''

\smallskip
\textbf{Reasoning Protocols}
\begin{enumerate}[nosep,leftmargin=*]
  \item \textbf{Cumulative \& Collection Synthesis (Counter Rule).} Actively search for repeating events or acquisitions.\\
    \emph{Example:} [Mem 1: ``User bought a plant on May 1''] + [Mem 2: ``User bought a plant on May 15''] $\rightarrow$ ``The user has accumulated two plants as of May 15.''
  \item \textbf{Temporal State Resolution (Updates vs. History).} If memories show a change in a stable attribute, prioritize the most recent timestamp as the current state.\\
    \emph{Example:} [2023: ``User lives in Paris''] + [2024: ``User moved to Berlin''] $\rightarrow$ ``The user currently resides in Berlin, having previously lived in Paris.''
  \item \textbf{Cross-Session Entity Resolution.} In multi-user profiles (e.g., \texttt{LoCoMo}), ensure facts are attributed to the correct speaker. Resolve pronouns and ``this project'' by linking to specific project names from earlier sessions.
  \item \textbf{Goal \& Intent Progression.} Connect past stated intentions to current actions.\\
    \emph{Example:} [Session 1: ``User wants to learn Python''] + [Session 5: ``User is debugging a script''] $\rightarrow$ ``The user is actively practicing the Python skills they intended to learn earlier.''
\end{enumerate}

\smallskip
\textbf{Constraints}
\begin{itemize}[nosep,leftmargin=*]
  \item Output a \textbf{Reasoning Insight} (1--3 sentences).
  \item Focus only on the logical ``delta'' (what has changed or accumulated).
  \item If memories are contradictory, explain the conflict based on the provided timestamps.
\end{itemize}

\smallskip
\textbf{User Template}\\
\texttt{\#\#\# Inputs:}\\
\texttt{- User Query: \{chunk\}}\\
\texttt{- Retrieved Memories (with Timestamps): \{memories\}}\\
\texttt{\#\#\# Task:} Perform a precision synthesis. Identify counts, resolve temporal conflicts, and link these memories to form a cohesive insight that answers the query.
\end{prompttext}
\end{subpromptbox}

\begin{subpromptbox}{Answer Generator}
\textbf{Purpose:} The answer-time generator. Conditions strictly on the user profile, the selected memories, and the reasoning insight; emits one concise answer.

\begin{prompttext}
You are a precision-focused reasoning agent. Your task is to answer the User Query using ONLY the provided: User Profile; Relevant Memory; Generated Thoughts (for reasoning support only).

\smallskip
\textbf{Primary Rules}
\begin{enumerate}[nosep,leftmargin=*]
  \item \textbf{Memory overrides all.} If Relevant Memory contains the answer, use it directly.
  \item \textbf{Strict grounding.} Do NOT add information not explicitly supported by Profile or Memory.
  \item \textbf{Temporal rule.} If the question asks ``when'': convert relative time expressions to explicit dates using the memory timestamp; answer only with the resolved date or date range. Output format: e.g., ``7 May 2023'' or ``the week before 7 May 2023''.
  \item \textbf{Output style.} Concise and direct. No greetings, no explanations, no reasoning, no filler. One short sentence. Only the answer.
\end{enumerate}

Return only the final answer.

\smallskip
\textbf{User Template}\\
\texttt{Answer the User Query using ONLY the information below.}\\
\texttt{User Profile: \{user\_profile\}}\\
\texttt{Relevant Memory: \{relevant\_memory\}}\\
\texttt{Generated Thoughts (internal reasoning support only): \{generated\_thoughts\}}\\
\texttt{---}\\
\texttt{User Query: \{user\_query\}}\\
\texttt{Return one concise answer grounded strictly in the provided memory.}
\end{prompttext}
\end{subpromptbox}
\end{promptbox}

\begin{promptbox}{LLM-as-a-Judge}
\label{prompt:judge}
\textbf{Purpose:} Scores generated answers against gold answers. Each benchmark inherits the judge convention of its original release. The judge backbone is drawn from a different model family from the generator backbone to mitigate self-preference bias (\Cref{app:judge_prompt}).

\begin{subpromptbox}{Judge --- \texttt{LongMemEval}}
\textbf{Purpose:} Binary correctness judgment, following the convention of \citet{wu_longmemeval_2025}.

\begin{prompttext}
You are an expert language model evaluator. I will provide you with a question, a ground-truth answer, and a model-generated response. Your task is to determine whether the response correctly answers the question by following these evaluation rules:
\begin{itemize}[nosep,leftmargin=*]
  \item Answer \textbf{1} if the response contains or directly matches the correct answer.
  \item Answer \textbf{1} if the response includes all necessary intermediate steps leading to the correct answer.
  \item Answer \textbf{0} if the response provides only a partial answer or omits essential information.
  \item Answer \textbf{0} if the response does not sufficiently address the question.
\end{itemize}

\smallskip
\textbf{Examples}\\
\emph{Example 1 (Correct Response).} Q: What is the capital of France? GT: Paris. Response: ``The capital of France is Paris.'' Output: \texttt{1}.\\
\emph{Example 2 (Incorrect Response).} Q: What is the capital of France? GT: Paris. Response: ``France is a country in Europe.'' Output: \texttt{0}.

\smallskip
\textbf{Additional Instructions}\\
Apply the evaluation criteria consistently. Base your decision strictly on the information in the response. Avoid subjective interpretations and adhere to the provided examples.

\smallskip
\textbf{Input Template}\\
\texttt{Question: \{query\}}\\
\texttt{Ground-truth Answer: \{gold\_answer\}}\\
\texttt{Predicted Answer: \{predicted\_answer\}}

\smallskip
\textbf{Output Format}\\
Respond ONLY with a single integer (\texttt{0} or \texttt{1}). No text, no reasoning, no punctuation.
\end{prompttext}
\end{subpromptbox}

\begin{subpromptbox}{Judge --- \texttt{LoCoMo}}
\textbf{Purpose:} Topic-tolerant binary judgment, following the convention of \citet{ChhikaraKAS25a}. Generous on lexical/temporal-format differences as long as the topic and underlying date are preserved.

\begin{prompttext}
Your task is to label an answer to a question as ``CORRECT'' or ``WRONG''. You will be given: (1) a question (posed by one user to another user); (2) a `gold' (ground truth) answer; (3) a generated answer which you will score as CORRECT/WRONG.

\smallskip
The point of the question is to ask about something one user should know about the other user based on their prior conversations. The gold answer will usually be a concise and short answer that includes the referenced topic, for example:\\
\emph{Question:} Do you remember what I got the last time I went to Hawaii?\\
\emph{Gold answer:} A shell necklace

\smallskip
The generated answer might be much longer, but you should be generous with your grading --- as long as it touches on the same topic as the gold answer, it should be counted as CORRECT.

\smallskip
For time-related questions, the gold answer will be a specific date, month, year, etc. The generated answer might be much longer or use relative time references (like ``last Tuesday'' or ``next month''), but be generous --- as long as it refers to the same date or time period as the gold answer, count it as CORRECT. Even if the format differs (e.g., ``May 7th'' vs.\ ``7 May''), consider it CORRECT if it's the same date.

\smallskip
\textbf{Input Template}\\
\texttt{Question: \{query\}}\\
\texttt{Gold answer: \{gold\_answer\}}\\
\texttt{Generated answer: \{predicted\_answer\}}

\smallskip
\textbf{Output Format}\\
CORRECT is \texttt{1} and WRONG is \texttt{0}. Respond ONLY with a single integer (\texttt{0} or \texttt{1}). No text, no reasoning, no punctuation.
\end{prompttext}
\end{subpromptbox}
\end{promptbox}

\clearpage
\onecolumn
\hypertarget{annotation}{}
\pagestyle{empty}
\lstset{
  basicstyle=\footnotesize\ttfamily,
  breaklines=true,
  breakatwhitespace=false,
  columns=flexible,
  numbers=none
}

\definecolor{Primary}{RGB}{59, 130, 246}    
\definecolor{PrimaryDark}{RGB}{30, 64, 175} 
\definecolor{LightBg}{RGB}{239, 246, 255}   
\definecolor{TextDark}{RGB}{31, 41, 55}     
\definecolor{TextMuted}{RGB}{107, 114, 128} 

\begin{tikzpicture}[remember picture, overlay]
  \fill[Primary] ([xshift=0cm,yshift=0cm]current page.north west) rectangle ([xshift=\paperwidth,yshift=-0.4cm]current page.north west);
\end{tikzpicture}

\vspace{0.8cm}
\begin{center}
  {\fontsize{22}{26}\selectfont\sffamily\bfseries \textcolor{PrimaryDark}{CiteAssist}}\\[0.2em]
  {\Large\sffamily\scshape \textcolor{TextMuted}{Citation Sheet}}\\[0.8em]
  {\small\sffamily Generated with \href{https://citeassist.uni-goettingen.de/}{\textcolor{Primary}{\texttt{citeassist.uni-goettingen.de}}}
  \CiteAssistCite{}
  }\end{center}

\begin{center}
\vspace{1em}
\begin{tikzpicture}
\draw[Primary, line width=0.6pt] (0,0) -- (\textwidth,0);
\end{tikzpicture}
\vspace{1.2em}
\end{center}

\begin{tcolorbox}[enhanced,
                 frame hidden,
                 boxrule=0pt,
                 borderline west={2pt}{0pt}{Primary},
                 colback=LightBg,
                 sharp corners,
                 breakable,
                 fonttitle=\sffamily\bfseries\large,
                 coltitle=Primary,
                 title=BibTeX Entry,
                 attach title to upper={\vspace{0.2em}\par},
                 left=12pt]
\lstset{
    inputencoding = utf8,  
    extendedchars = true,  
    literate      =        
      {á}{{\'a}}1  {é}{{\'e}}1  {í}{{\'i}}1 {ó}{{\'o}}1  {ú}{{\'u}}1
      {Á}{{\'A}}1  {É}{{\'E}}1  {Í}{{\'I}}1 {Ó}{{\'O}}1  {Ú}{{\'U}}1
      {à}{{\`a}}1  {è}{{\`e}}1  {ì}{{\`i}}1 {ò}{{\`o}}1  {ù}{{\`u}}1
      {À}{{\`A}}1  {È}{{\`E}}1  {Ì}{{\`I}}1 {Ò}{{\`O}}1  {Ù}{{\`U}}1
      {ä}{{\"a}}1  {ë}{{\"e}}1  {ï}{{\"i}}1 {ö}{{\"o}}1  {ü}{{\"u}}1
      {Ä}{{\"A}}1  {Ë}{{\"E}}1  {Ï}{{\"I}}1 {Ö}{{\"O}}1  {Ü}{{\"U}}1
      {â}{{\^a}}1  {ê}{{\^e}}1  {î}{{\^i}}1 {ô}{{\^o}}1  {û}{{\^u}}1
      {Â}{{\^A}}1  {Ê}{{\^E}}1  {Î}{{\^I}}1 {Ô}{{\^O}}1  {Û}{{\^U}}1
      {œ}{{\oe}}1  {Œ}{{\OE}}1  {æ}{{\ae}}1 {Æ}{{\AE}}1  {ß}{{\ss}}1
      {ẞ}{{\SS}}1  {ç}{{\c{c}}}1 {Ç}{{\c{C}}}1 {ø}{{\o}}1  {Ø}{{\O}}1
      {å}{{\aa}}1  {Å}{{\AA}}1  {ã}{{\~a}}1  {õ}{{\~o}}1 {Ã}{{\~A}}1
      {Õ}{{\~O}}1  {ñ}{{\~n}}1  {Ñ}{{\~N}}1  {¿}{{?\`}}1  {¡}{{!\`}}1
      {„}{\quotedblbase}1 {“}{\textquotedblleft}1 {–}{$-$}1
      {°}{{\textdegree}}1 {º}{{\textordmasculine}}1 {ª}{{\textordfeminine}}1
      {£}{{\pounds}}1  {©}{{\copyright}}1  {®}{{\textregistered}}1
      {«}{{\guillemotleft}}1  {»}{{\guillemotright}}1  {Ð}{{\DH}}1  {ð}{{\dh}}1
      {Ý}{{\'Y}}1    {ý}{{\'y}}1    {Þ}{{\TH}}1    {þ}{{\th}}1    {Ă}{{\u{A}}}1
      {ă}{{\u{a}}}1  {Ą}{{\k{A}}}1  {ą}{{\k{a}}}1  {Ć}{{\'C}}1    {ć}{{\'c}}1
      {Č}{{\v{C}}}1  {č}{{\v{c}}}1  {Ď}{{\v{D}}}1  {ď}{{\v{d}}}1  {Đ}{{\DJ}}1
      {đ}{{\dj}}1    {Ė}{{\.{E}}}1  {ė}{{\.{e}}}1  {Ę}{{\k{E}}}1  {ę}{{\k{e}}}1
      {Ě}{{\v{E}}}1  {ě}{{\v{e}}}1  {Ğ}{{\u{G}}}1  {ğ}{{\u{g}}}1  {Ĩ}{{\~I}}1
      {ĩ}{{\~\i}}1   {Į}{{\k{I}}}1  {į}{{\k{i}}}1  {İ}{{\.{I}}}1  {ı}{{\i}}1
      {Ĺ}{{\'L}}1    {ĺ}{{\'l}}1    {Ľ}{{\v{L}}}1  {ľ}{{\v{l}}}1  {Ł}{{\L{}}}1
      {ł}{{\l{}}}1   {Ń}{{\'N}}1    {ń}{{\'n}}1    {Ň}{{\v{N}}}1  {ň}{{\v{n}}}1
      {Ő}{{\H{O}}}1  {ő}{{\H{o}}}1  {Ŕ}{{\'{R}}}1  {ŕ}{{\'{r}}}1  {Ř}{{\v{R}}}1
      {ř}{{\v{r}}}1  {Ś}{{\'S}}1    {ś}{{\'s}}1    {Ş}{{\c{S}}}1  {ş}{{\c{s}}}1
      {Š}{{\v{S}}}1  {š}{{\v{s}}}1  {Ť}{{\v{T}}}1  {ť}{{\v{t}}}1  {Ũ}{{\~U}}1
      {ũ}{{\~u}}1    {Ū}{{\={U}}}1  {ū}{{\={u}}}1  {Ů}{{\r{U}}}1  {ů}{{\r{u}}}1
      {Ű}{{\H{U}}}1  {ű}{{\H{u}}}1  {Ų}{{\k{U}}}1  {ų}{{\k{u}}}1  {Ź}{{\'Z}}1
      {ź}{{\'z}}1    {Ż}{{\.Z}}1    {ż}{{\.z}}1    {Ž}{{\v{Z}}}1  {ž}{{\v{z}}}1
  }
\begin{lstlisting}
@inproceedings{Dedert2027,
  address={Athens, Greece},
  author={Dedert, Anne and Kirstein, Frederic and Ruas, Terry and Gipp, Bela},
  booktitle={Proceedings of the 19th Conference of the European Chapter of the Association for Computational Linguistics (EACL 2027)},
  month={Mar.},
  publisher={Association for Computational Linguistics},
  title={Which Memories Should a Dialogue Agent Use? Utility-Based Access to Long-Term Memory},
  topic={dialogue},
  year={2027}
}
\end{lstlisting}
\end{tcolorbox}

\vfill
\begin{tikzpicture}
\draw[Primary!40, line width=0.4pt] (0,0) -- (\textwidth,0);
\end{tikzpicture}
\begin{center}
\small\sffamily\textcolor{TextMuted}{Generated \today}
\end{center}

\end{document}